\documentclass{article}
\usepackage{microtype}
\usepackage{graphicx}
\usepackage{booktabs}
\usepackage{amsmath,amssymb}
\usepackage{amsthm}
\newtheorem{proposition}{Proposition}
\usepackage{float}
\usepackage{hyperref}
\usepackage{xcolor}
\usepackage{colortbl}
\usepackage{appendix}
\newcommand{\ourrow}{\rowcolor[gray]{0.90}}
\usepackage[accepted]{mlsys2025}
\makeatletter
\renewcommand{\Notice@String}{Preprint.}
\renewcommand{\printAffiliationsAndNotice}[1]{%
  {\let\thefootnote\relax
   \footnotetext{\hspace*{-\footnotesep}\raggedright #1%
     \textsuperscript{1}Pohang University of Science and Technology (POSTECH). \\
     Emails: \mbox{\{sihyeon.ha, yoseb.jeon\}@postech.ac.kr}.
     \Notice@String}}}
\makeatother
\hypersetup{pdfsubject={}}

\newcommand{\geneval}{GenEval}

\newcommand{\xhat}{\ensuremath{\hat{x}_0}}
\newcommand{\denseopt}{\mathrm{dense}}
\mlsystitlerunning{Elastic Rank Allocation for Fine-Grained Quality-Latency Control in Diffusion Transformers}
\begin{document}
\raggedbottom
\twocolumn[
\mlsystitle{\texorpdfstring{Elastic Rank Allocation for Fine-Grained Quality-Latency Control in Diffusion Transformers}{Elastic Rank Allocation for Fine-Grained Quality-Latency Control in Diffusion Transformers}}
\mlsyssetsymbol{corr}{*}
\begin{mlsysauthorlist}
\mlsysauthor{Sihyeon Ha}{postech}
\mlsysauthor{Yo-Seb Jeon}{corr,postech}
\end{mlsysauthorlist}
\mlsysaffiliation{postech}{Pohang University of Science and Technology (POSTECH)}
\mlsyskeywords{diffusion serving, low-rank, elastic inference}
\vskip 0.3in

\begin{abstract}
Advances in flow matching and distillation have enabled modern diffusion models to generate high-quality outputs with fewer sampling steps. With fewer steps, however, changing the step count by one alters a larger fraction of per-request computation, making step-count-based quality-latency control increasingly coarse. We propose {\em ElasticRank}, which enables fine-grained quality–latency control by adapting ranks across modules and sampling steps. ElasticRank employs activation-whitened singular value decomposition to construct nested low-rank approximations, allowing rank configurations to be switched across requests or within a sampling trajectory without additional factor transfers. Under a measured-latency budget, ElasticRank jointly allocates ranks across modules and sampling steps to minimize a proxy for trajectory error. We further establish a bound on the optimality gap of the resulting rank allocation with respect to this proxy. Experiments on FLUX.1-dev demonstrate that ElasticRank achieves a superior quality–latency trade-off compared with step-count-only control.
\end{abstract}
]

\begin{NoHyper}
\printAffiliationsAndNotice{\raggedright\textsuperscript{*}Corresponding author. }
\end{NoHyper}

\begin{figure*}[t]
\centering
\includegraphics[width=\textwidth]{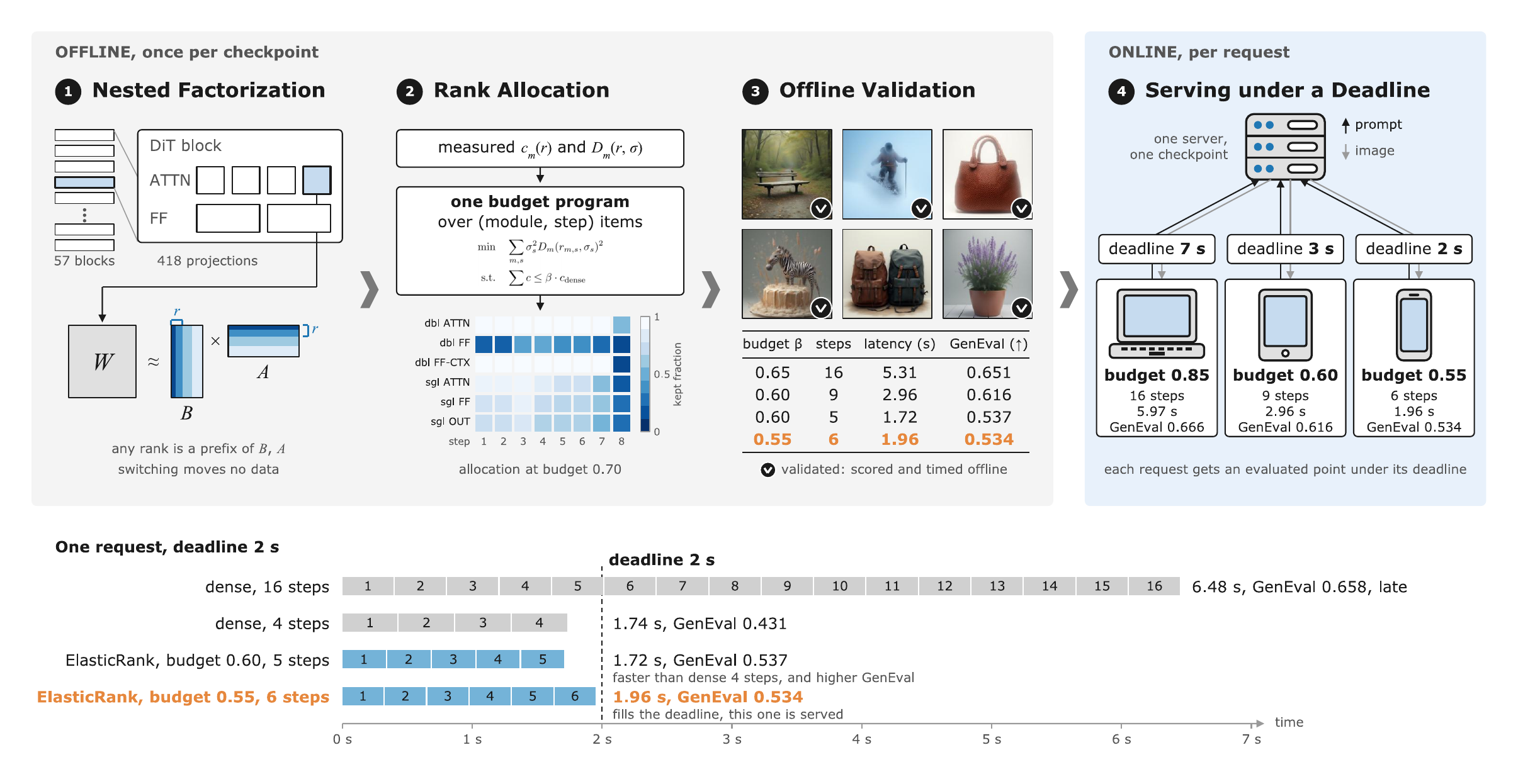}
\vspace{-8mm}
\caption{Nested factors enable per-step rank control, and evaluated
operating points support deadline-aware serving. FLUX.1-dev examples
show the ElasticRank schedules selected for 7-, 3-, and 2-s deadlines
(upper right) and candidate schedules for one request with a 2-s
deadline (bottom), with the selected six-step schedule highlighted.}
\label{fig:overview}
\end{figure*}

\section{Introduction}
Image-generation serving must handle fluctuating request demand,
as is common in online services~\cite{shahrad2020serverless}.
As request load approaches GPU capacity, queueing delays grow and
deadline misses become more likely~\cite{gujarati2020clockwork}.
Reducing per-request computation can alleviate congestion but may
lower image quality. A server therefore needs runtime control over
per-request computation to balance image quality and serving latency.

For a fixed diffusion checkpoint, the number of sampling steps is a
primary determinant of inference latency.
Samplers~\cite{song2021ddim,karras2022edm,lu2022dpmsolver}
reduced the roughly 1,000 denoising evaluations used in
the denoising diffusion probabilistic model
(DDPM)~\cite{ho2020ddpm} to tens. Flow-matching and rectified-flow
objectives~\cite{lipman2023flow,liu2023rectified,esser2024sd3}
enabled sampling with fewer steps, and
distillation~\cite{sauer2024ladd,sauer2024add,luo2023lcm,lin2024lightning}
produced checkpoints intended for few-step sampling.
As generation moves toward fewer steps, changing the count by one
alters a larger fraction of inference compute, making step count
a coarse quality-latency control.

We propose \emph{ElasticRank}, which enables fine-grained quality--latency control by adapting the rank of each projection module
at each sampling step.
For each module, a single activation-whitened singular value
decomposition (SVD) constructs a shared pair of factor matrices.
Truncating these factors to their leading $r$ components yields nested
rank-$r$ approximations (Fig.~\ref{fig:overview}).
Because all rank configurations reuse the same factors, ElasticRank
can switch configurations across requests or within a sampling
trajectory without retraining or reloading factor data.
In our implementation, rank switching incurs microsecond-scale
overhead, negligible relative to the seconds of inference time
per request.

The effectiveness of this control depends on how ranks are allocated,
as the impact of low-rank approximation varies across modules and
sampling steps.
For rectified-flow models, velocity prediction errors induce
noise-dependent errors in the estimated clean latent, motivating
a noise-weighted proxy for trajectory error.
For each fixed step count, ElasticRank combines measured velocity
distortions with shape-specific latency measurements to allocate
ranks jointly across modules and steps, minimizing this proxy
under an inference-latency budget.
We use a marginal allocation rule based on the lower convex hulls
of the latency--distortion profiles and bound its optimality gap
for the proxy objective.
Applying this allocation procedure across different step counts
yields candidate operating points, each pairing a step count
with a corresponding rank schedule for runtime selection.

On FLUX.1-dev, ElasticRank improves the measured quality--latency
trade-off over step-count-only control with the dense model. At every tested
step count, it offers lower-latency configurations without an observed
\geneval{}~\cite{ghosh2023geneval} score decrease exceeding
the reported per-cell interval.

\textbf{Contributions.}
(1) A training-free rank control from one activation-whitened SVD per
projection, with nested rank prefixes and per-module, per-step rank
selection.
(2) A rank allocator that approximately minimizes a trajectory-error
proxy under a measured-latency budget, with a bound on its gap
to the proxy optimum.
(3) A measured FLUX.1-dev quality--latency frontier and a
deadline-serving evaluation showing higher delivered quality per arrival
than the step-count-only control with the dense model under the same control logic.

\section{Related Work}
\label{sec:related}

\textbf{Sampling schedules and step-wise computation.}
Numerical samplers~\cite{song2021ddim,karras2022edm,lu2022dpmsolver}
reduce the number of denoising evaluations through alternative
sampling trajectories and solvers, while
distillation~\cite{sauer2024add,sauer2024ladd,luo2023lcm,lin2024lightning}
produces checkpoints specialized for few-step generation.
Beyond reducing step count, OMS-DPM~\cite{liu2023omsdpm}
selects among pretrained models at different sampling steps
under a generation-time budget, while
eDiff-I~\cite{balaji2022ediffi} trains expert denoisers
specialized for different noise intervals.
Such step-wise model selection relies on multiple
pretrained models or specialized denoisers.

\textbf{Caching across sampling steps.}
DeepCache~\cite{ma2024deepcache} reuses high-level U-Net
features across adjacent sampling steps while updating
lower-level features.
For video diffusion, TeaCache~\cite{liu2024teacache}
uses inexpensive, timestep-modulated input differences
to determine when previous model outputs can be reused.
The quality--compute trade-off therefore depends
on how aggressively intermediate results are reused.

\textbf{Quantization.}
Post-training quantization~\cite{li2023qdiffusion},
low-bit quantization with fine-tuning~\cite{sui2024bitsfusion},
and timestep-aware methods~\cite{so2024tdq,huang2024tfmq}
reduce numerical precision while addressing sensitivity
to quantization. SVDQuant~\cite{li2025svdquant} uses a
high-precision low-rank branch to handle quantization
outliers, while ViDiT-Q~\cite{zhao2024viditq} reports
end-to-end acceleration with specialized W8A8 and W4A8
kernels. The latency benefits and runtime flexibility
of precision changes depend on supported kernels and
quantized representations.

\textbf{Structural pruning and routing.}
Structural methods reduce computation by removing or
bypassing parts of the network. Depth pruning directly
reduces the number of executed transformer blocks.
TinyFusion~\cite{fang2025tinyfusion} learns which blocks
to remove and uses fine-tuning to recover generation quality.
Dynamic Diffusion Transformer~\cite{zhao2025dydit}
instead adapts model width across sampling steps and
routes tokens according to spatial importance.
Both approaches require model adaptation to obtain
their reduced-computation configurations.

\textbf{Low-rank factorization and allocation.}
For language models, ASVD~\cite{yuan2023asvd} uses
activation statistics to improve weight decomposition,
while SVD-LLM~\cite{wang2024svdllm} combines
truncation-aware whitening with parameter updates.
EoRA~\cite{liu2024eora} uses activation-aware low-rank
factors to compensate for errors in compressed models.
More closely related, FlexRank~\cite{zaccone2026flexrank}
constructs nested low-rank submodels, selects rank
profiles under parameter budgets through dynamic
programming, and refines shared factors by distillation.
ElasticRank instead uses training-free nested
factorization and jointly allocates ranks across modules
and sampling steps under measured latency budgets.

\textbf{Serving systems.}
Clockwork~\cite{gujarati2020clockwork} provides
predictable-latency deep neural network serving, while
INFaaS~\cite{romero2021infaas} selects from
accuracy-latency model variants and
Proteus~\cite{ahmad2024proteus} adapts model accuracy
to load. For text-to-image generation,
Nirvana~\cite{agarwal2024nirvana} reuses intermediate
denoising states across requests.
DiffServe~\cite{ahmad2025diffserve} uses query-aware
model cascades, while Argus~\cite{agarwal2025argus}
selects prompt-dependent approximation configurations.
MoDM~\cite{xia2026modm} combines image caching with
a mixture of diffusion models for serving under
service-level objectives.
ElasticRank instead constructs rank-allocated operating
points from a single checkpoint across multiple step
counts, enabling deadline-aware selection without
requiring multiple model variants.

\section{Elastic Rank}
\label{sec:model}
ElasticRank enables fine-grained quality--latency control from a single pretrained checkpoint without additional training.
We describe activation-aware factorization, measured latency, and
noise-dependent distortion for rank allocation across
modules and sampling steps.
The resulting schedules form offline-evaluated
quality--latency operating points for deadline-aware
serving on a single GPU that processes one request at a time.

\subsection{Activation-aware factorization}
\label{sec:factor}

Consider a transformer projection $m$ with weight
$W_m\in\mathbb{R}^{d_\text{out}\times d_\text{in}}$.
Low-rank factorization approximates $W_m$ by $BA$,
where $B\in\mathbb{R}^{d_\text{out}\times r}$ and
$A\in\mathbb{R}^{r\times d_\text{in}}$, with
$r\le r_{\max}=\min(d_\text{in},d_\text{out})$.
This replaces the original projection $W_mx$
with two successive multiplications, $B(Ax)$.

A standard approach minimizes the weight reconstruction error,
\begin{equation}
\min_{B,A}\|W_m-BA\|_F^2.
\label{eq:weight-error}
\end{equation}
By the Eckart--Young theorem~\cite{eckart1936approximation},
truncated SVD gives an optimal rank-$r$ approximation.
However, weight-space error ignores the input activation
distribution and may not minimize projection-output error.

We instead consider the expected squared output error.
With the input second moment $\Sigma_m=\mathbb{E}[xx^\top]$,
estimated from calibration prompts, this error becomes
\begin{equation}
\begin{aligned}
\mathbb{E}_x\|(W_m-BA)x\|_2^2
&=\|(W_m-BA)\Sigma_m^{1/2}\|_F^2.
\end{aligned}
\label{eq:output-error}
\end{equation}

To ensure well-defined whitening and inverse whitening,
we clamp small eigenvalues of the input moment.
Let $\Sigma_m=V_m\operatorname{diag}(\lambda_{m,j})V_m^\top$
and $\tau_m=\max(10^{-6}\lambda_{m,\max},10^{-12})$.
The clamped moment is
\begin{equation}
\widetilde{\Sigma}_m
=V_m\operatorname{diag}\!\big(
\max(\lambda_{m,j},\tau_m)\big)V_m^\top.
\label{eq:clamped-moment}
\end{equation}
The resulting regularized objective is
\begin{equation}
\min_{\operatorname{rank}(BA)\le r}
\big\|(W_m-BA)\widetilde{\Sigma}_m^{1/2}\big\|_F^2.
\label{eq:whitened}
\end{equation}
Clamping changes the error metric, so the optimality
statements below concern $\widetilde{\Sigma}_m$
rather than the unclamped empirical moment.

\begin{figure}[t]
\centering
\includegraphics[width=\columnwidth]{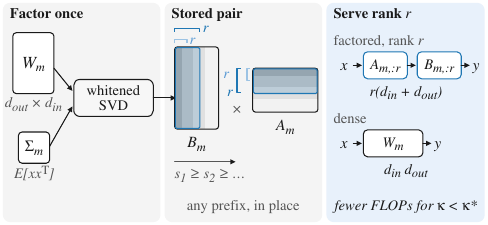}
\vspace{-7mm}
\caption{Activation-whitened SVD constructs nested factors $B_m$ and
$A_m$ for projection $W_m$. Serving selects rank-specific prefixes
or the dense path. The factored path executes two matrix multiplications.}
\label{fig:mech}
\end{figure}

This is a standard low-rank approximation problem
in the whitened space. Its SVD is
\begin{equation}
W_m\widetilde{\Sigma}_m^{1/2}
=U_m\operatorname{diag}(s_m)Q_m^\top,
\label{eq:whitened-svd}
\end{equation}
where $s_{m,1}\ge s_{m,2}\ge\cdots$.
Applying truncated SVD and mapping the solution
back to the original coordinates gives the stored factors
\begin{equation}
B_m=U_m\operatorname{diag}(\sqrt{s_m}),
\label{eq:factor-B}
\end{equation}
\begin{equation}
A_m=\operatorname{diag}(\sqrt{s_m})Q_m^\top
\widetilde{\Sigma}_m^{-1/2},
\label{eq:factor-A}
\end{equation}
and the rank-$r$ approximation
\begin{equation}
\hat W_{m,r}=B_{m,:r}A_{m,:r}.
\label{eq:closedform}
\end{equation}
Here $B_{m,:r}$ contains the first $r$ columns and
$A_{m,:r}$ the first $r$ rows. The $\sqrt{s_{m,i}}$
terms split each whitened singular value symmetrically
between the two factors. Every rank is a prefix of the
same stored pair, requiring no additional factorization
when the rank changes (Figure~\ref{fig:mech}).
Under a Kronecker-factored curvature approximation with
identity output-side weighting, the objective also admits
a regularized, one-sided second-order interpretation
(Appendix~\ref{app:kfac}).

The original projection $W_m$ is retained as a separate
dense option, denoted $r=\denseopt$. This option is not obtained
from Equation~\eqref{eq:closedform}.

\begin{proposition}[nesting]
\label{prop:nesting}
For every integer $1\le r<r_{\max}$, the prefix
$\hat W_{m,r}=B_{m,:r}A_{m,:r}$ attains the minimum in
Equation~\eqref{eq:whitened}. Successive prefixes satisfy
\begin{equation}
\hat W_{m,r+1}=\hat W_{m,r}+
s_{m,r+1}\,u_{m,r+1}\,q_{m,r+1}^\top
\widetilde{\Sigma}_m^{-1/2},
\label{eq:nested}
\end{equation}
where $u_{m,i}$ and $q_{m,i}$ are columns of $U_m$ and $Q_m$.
\end{proposition}
\begin{proof}
The result follows from Eckart and Young applied to the
whitened operator $W_m\widetilde{\Sigma}_m^{1/2}$
(Appendix~\ref{app:proofs}).
\end{proof}

As $r$ increases, the reconstruction residual under
Equation~\eqref{eq:whitened} is nonincreasing.
This does not guarantee monotone final-image quality.

\subsection{Quality and latency trade-offs}
\label{sec:latency}
Choosing a shorter factor prefix reduces the projection rank
but introduces approximation error. It also need not accelerate
execution, because a factored projection uses two general matrix multiplications (GEMMs), whereas the
dense projection uses one. Rank allocation therefore requires
both a measure of approximation-induced distortion and the
actual latency of each option. We first characterize execution
cost and then construct the distortion measure.

The factored and dense paths require
$r(d_\text{in}+d_\text{out})$ and $d_\text{in}d_\text{out}$
multiply-accumulates per token, respectively. Writing the kept
fraction as $\kappa=r/r_{\max}$, the factored path has lower
arithmetic cost for $\kappa<\kappa^\star$, where
\begin{equation}
\kappa^\star=\frac{d_\text{in}d_\text{out}}
{r_{\max}(d_\text{in}+d_\text{out})},
\qquad r_{\max}=\min(d_\text{in},d_\text{out}).
\label{eq:breakeven}
\end{equation}
This threshold is $0.5$ for square attention projections
and $0.8$ for four-to-one feed-forward projections.
Thus attention projections require larger rank reductions
to lower arithmetic cost. The thresholds do not guarantee
lower runtime, however, because GEMM overhead and kernel
behavior also matter. On representative FLUX.1-dev shapes,
measured bf16 break-even fractions are close to these
arithmetic thresholds (Appendix Table~\ref{tab:breakeven}).
ElasticRank profiles dense and factored execution at the
serving token count for each projection shape and candidate
rank. Only ranks measured faster than the corresponding
dense path enter the selectable set (Equation~\eqref{eq:options}).

\subsection{Velocity distortion and cost}
\label{sec:distortion}
For the latent-space rectified-flow parameterization used by
FLUX, a noisy state interpolates linearly between a clean
latent $x_0$ and noise $\epsilon$:
\begin{equation}
x_\sigma=(1-\sigma)x_0+\sigma\epsilon,
\qquad v^\star=\epsilon-x_0.
\end{equation}
For a model-predicted velocity $v(x_\sigma)$, this relation
gives the clean-latent estimate
\begin{equation}
\xhat=x_\sigma-\sigma\,v(x_\sigma),
\qquad
\Delta\xhat=-\sigma\,\Delta v,
\label{eq:x0}
\end{equation}
where the second identity holds for a velocity perturbation
$\Delta v$ at a fixed state $x_\sigma$. Thus the same velocity
error affects the fixed-state estimate differently at
different noise levels. Moreover, reducing a projection's
rank can perturb the model output by different amounts
across modules and noise levels. This motivates measuring
velocity distortion for each module, rank, and noise level.

For prompt $p$, let $v_p$ denote the dense model's predicted
velocity and $v_{m\to r,p}$ the velocity with only module
$m$ replaced by $\hat W_{m,r}$. Their relative deviation is
\begin{equation}
D_{m,p}(r,\sigma)
=\frac{\lVert v_{m\to r,p}(x_{\sigma,p})
-v_p(x_{\sigma,p})\rVert_2}
{\lVert v_p(x_{\sigma,p})\rVert_2}.
\label{eq:distortion}
\end{equation}
We aggregate prompts as a ratio of pooled squared errors,
not as the arithmetic mean of per-prompt ratios:
\begin{equation}
D_m(r,\sigma)^2
=\frac{\sum_{p\in P}\lVert v_{m\to r,p}(x_{\sigma,p})
-v_p(x_{\sigma,p})\rVert_2^2}
{\sum_{p\in P}\lVert v_p(x_{\sigma,p})\rVert_2^2}.
\label{eq:pooled-distortion}
\end{equation}
We call $D_m$ the velocity distortion. The discarded
singular spectrum characterizes the local projection error,
but does not by itself provide a comparable measure of
network-output distortion across modules. Velocity distortion
is distinct from the final clean-latent error measured
after a full sampling trajectory.

Because distortion can change along the sampling trajectory,
we build a table at multiple noise levels rather than
calibrating at one state. Dense 16-step runs on the calibration
prompts provide cached transformer inputs at six noise levels,
from the first step to a late one. For each table entry,
only module $m$ is replaced by its rank-$r$ prefix and
the cached state is re-evaluated with all other modules
dense. Each entry therefore requires one forward evaluation,
not a complete generation.

\begin{figure}[t]
\centering
\includegraphics[width=\columnwidth]{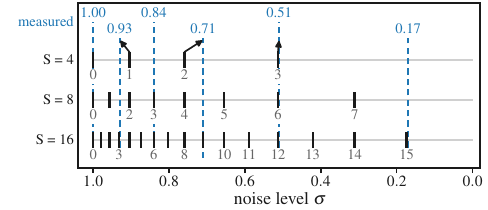}
\vspace{-7mm}
\caption{Six noise levels used to measure the distortion table
(dashed lines), compared with the sampler levels for three
step counts. Arrows for the four-step schedule indicate the
lookup index $\lfloor6s/S\rfloor$.}
\label{fig:sigmamap}
\end{figure}

Serving with $S$ steps generally visits different noise levels
than the six cached states. For step $s=0,\ldots,S-1$, we use
the measured level at trajectory index $\lfloor6s/S\rfloor$,
denoted $\sigma_s$ (Figure~\ref{fig:sigmamap}). This lookup
approximates the step's noise level without interpolating
between measured states. In particular, $\sigma_s$ denotes
the cached level used for the distortion estimate, not
necessarily the exact noise level visited by the sampler.

Using Equation~\eqref{eq:pooled-distortion}, the mean squared
perturbation of the fixed-state clean-latent estimate for
item $i=(m,s)$ is
\begin{equation}
\begin{aligned}
d_{ir}
&=\frac{\sigma_s^2}{|P|}\sum_{p\in P}
\lVert v_p(x_{\sigma_s,p})\rVert^2
D_{m,p}(r,\sigma_s)^2\\
&=\sigma_s^2\,\overline{\lVert v\rVert^2}(\sigma_s)
D_m(r,\sigma_s)^2,\qquad i=(m,s).
\end{aligned}
\label{eq:item}
\end{equation}
Here $\overline{\lVert v\rVert^2}(\sigma)$ is the mean
squared velocity norm over prompts at level $\sigma$.
The pooling identity is exact for the measured prompts.
The released schedules approximate the level-specific
$\overline{\lVert v\rVert^2}(\sigma_s)$ by its grand mean
over the two table prompts and six levels. Since this
positive factor is then common to all items,
Equation~\eqref{eq:alloc} omits it.
Across noise levels, the mean squared velocity norm
varies by a factor of $1.62$.
Retaining the level-specific weight changes a median
$7.2\%$ of module-step choices and improves the corrected
objective by $2.0\%$. All reported schedules use the grand-mean weighting.
The level-specific re-solve is only a sensitivity analysis.
The reported certificates apply to the grand-mean-weighted objective.

The rank allocator minimizes a measured surrogate rather
than full-trajectory clean-latent error. For item $i=(m,s)$,
let $\delta_i=-\sigma_s\Delta v_{m,s}$ denote the
fixed-state clean-latent perturbation evaluated with all
other modules dense.
\begin{equation}
\begin{aligned}
\mathbb{E}\Big\lVert\sum_i\delta_i\Big\rVert^2
=\sum_i\mathbb{E}\lVert\delta_i\rVert^2
+2\sum_{i<j}\mathbb{E}
\langle\delta_i,\delta_j\rangle.
\end{aligned}
\label{eq:cross-decomposition}
\end{equation}
The allocation objective retains the individual squared
terms but omits the pairwise cross terms, which need not
vanish and may have either sign. It also neglects
interactions among simultaneously modified modules and
error propagation through subsequent sampler states.
Thus the surrogate need not equal the clean-latent
error measured after the full sampling trajectory.
The certificate in Section~\ref{sec:alloc} bounds only
this surrogate. Appendix~\ref{app:measured} compares the two.

Cost $c_m(r)$ is the per-shape latency measured in
Section~\ref{sec:latency}, including overhead not
captured by Equation~\eqref{eq:breakeven}.
The dense option has cost $c_m(\denseopt)$ and zero
distortion under the surrogate. Distortion and latency
are measured at the twelve ranks
$\mathcal{R}=\{256,512,\dots,3072\}$. We do not
interpolate between ranks without measurements.
A factored rank whose latency is not lower than that
of dense is dominated by the dense option and can be
discarded. Module $m$ therefore offers
\begin{equation}
\begin{aligned}
\mathcal{O}_m=\{\denseopt\}\cup\big\{\,r\in\mathcal{R}:{}&
 r\le r_{\max},\\
&c_m(r)<c_m(\denseopt)\,\big\},
\end{aligned}
\label{eq:options}
\end{equation}
with $r_{\max}$ the full rank of the module's shape.
About half of the measured ranks per module are faster
than dense and enter the program alongside the dense
option. Square attention projections, which make up most
of the model's projections, retain fewer ranks than
rectangular feed-forward projections. Thus each module
contributes a short list of measured options rather than
a continuous interval to be rounded, and every served
schedule selects only from this list. The grid spacing
limits measurement cost (Appendix~\ref{sec:protocol}).

\begin{figure}[t]
\centering
\includegraphics[width=\columnwidth]{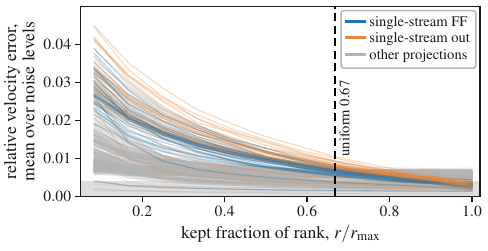}
\vspace{-7mm}
\caption{Measured velocity distortion $D_m(r,\sigma)$,
averaged over six noise levels, against kept fraction for
all FLUX.1-dev projections. Single-stream feed-forward
and output projections are highlighted, with the bf16
full-rank floor shaded and one uniform setting marked.}
\label{fig:whyalloc}
\end{figure}

Figure~\ref{fig:whyalloc} motivates module-specific
rank allocation. At the same kept fraction, measured
velocity distortion varies by an order of magnitude
across modules. The distortion table also captures
variation across noise levels.
Uniform keep also incurs two GEMMs for each factored
projection, including square attention projections
with an arithmetic break-even fraction of $0.5$.
The next section therefore allocates ranks across
module-step pairs, with negligible measured rank-switching
cost between steps.

\section{Module and Step Allocation}
\label{sec:alloc}

\subsection{One separable program}
Section~\ref{sec:distortion} provides measured distortion and
latency for each rank choice. We jointly allocate ranks across
modules and sampling steps under a shared latency budget.
Step $s = 0, \dots, S-1$ reads the table at $\sigma_s$ as in
Section~\ref{sec:distortion}. For each of the $418 \times S$ items,
the decision $x_{m,s}$ ranges over the option set $\mathcal{O}_m$ of
Equation~\eqref{eq:options},
\begin{equation}
\begin{aligned}
\min_x ~&\sum_{m,s} \sigma_s^2\, D_m(x_{m,s}, \sigma_s)^2 \\
\text{s.t.}~~&
\sum_{m,s} \tfrac{c_m(x_{m,s})}{S}
\le \beta \sum_m c_m(\denseopt),
\end{aligned}
\label{eq:alloc}
\end{equation}
Here $\beta \in [\beta_{\min},1]$ is the allowed fraction
of measured dense projection latency. The minimum
feasible budget ratio is
\begin{equation}
\beta_{\min} =
\frac{\sum_m \min_{a\in\mathcal{O}_m} c_m(a)}
{\sum_m c_m(\denseopt)}.
\label{eq:beta-min}
\end{equation}
This budget covers measured projection calls only.
Rank-independent transformer work and runtime overhead
are excluded from the budget but included in the measured
or refit end-to-end latencies used to admit operating points.
Write $\mathcal{B} = \beta \sum_m c_m(\denseopt)$ for this budget.

The objective in Equation~\eqref{eq:alloc} sums the
individual fixed-state perturbation terms of
Equation~\eqref{eq:item}, neglecting the cross terms
and propagation effects discussed in
Section~\ref{sec:distortion}. It further replaces
the level-specific
$\overline{\lVert v\rVert^2}(\sigma_s)$ with its
grand mean over two calibration prompts and six
measured levels. This common positive factor is
omitted without changing the optimizer. Prompt
pooling is exact for the calibration prompts,
whereas the omitted interactions and the
grand-mean substitution are modeling approximations.

The resulting objective is separable by construction,
without assuming that perturbations are orthogonal
or that the surrogate equals full-trajectory clean-latent error.
The dual certificate bounds the optimization gap
for this surrogate only, not full-trajectory error
or image quality. Serving-point quality and latency
are checked offline as described in
Section~\ref{sec:serving}.
We use the same objective across step counts without
fitting step-count-specific weights.
Section~\ref{sec:boundary} discusses its limitations.

The measured rank-switching cost is negligible relative to
inference latency, so no transition term couples ranks across
adjacent steps. A non-negligible switching cost would prevent
itemwise separability of the Lagrangian. Each option's cost
$c_m(r)/S$ depends on the module and rank but not on the step,
whereas distortion depends on both the module and step.
The dense option is inside the decision set, so declining the
factorization is part of the program rather than a rule applied
after it.

\subsection{Solution and bound}
\label{sec:waterfill}
Equation~\eqref{eq:alloc} couples its items through the budget constraint.
Formulating the Lagrangian subproblem for a multiplier $\lambda \ge 0$ yields
\begin{equation}
\min_{x}\; \sum_{m,s} \Big[\, \sigma_s^2 D_m(x_{m,s}, \sigma_s)^2
+ \lambda\, \tfrac{c_m(x_{m,s})}{S} \,\Big],
\label{eq:lagrangian}
\end{equation}
which separates the terms across the items. Subtracting $\lambda\mathcal{B}$
from its minimum gives a lower bound on the original optimum
(Proposition~\ref{prop:bound}).
This is a standard Lagrangian bound for resource allocation with
a coupling constraint~\cite{everett1963generalized}.
ElasticRank applies discrete marginal
allocation~\cite{fox1966discrete,ibaraki1988resource}
to measured latency-distortion options for each module
and sampling step.

For item $i=(m,s)$, write $\mathcal{O}_i=\mathcal{O}_m$,
$c_{ir}=c_m(r)/S$, and $d_{ir}=\sigma_s^2D_m(r,\sigma_s)^2$ for
$r\in\mathcal{O}_i$. Let $H_i$ contain the options whose points are
vertices on the nonincreasing portion of the lower convex hull of
$\{(c_{ir},d_{ir}):r\in\mathcal{O}_i\}$.

\begin{proposition}[the lower hull preserves Lagrangian minima]
\label{prop:hull}
For every $\lambda \ge 0$,
\begin{equation}
\min_{r\in\mathcal{O}_i} [d_{ir}+\lambda c_{ir}]
= \min_{r\in H_i} [d_{ir}+\lambda c_{ir}] .
\end{equation}
\end{proposition}
\begin{proof}
A linear objective attains its minimum over a finite set at some
vertex of its convex hull. For $\lambda \ge 0$, such a vertex can
be chosen on the nonincreasing lower boundary.
\end{proof}

Order the vertices of $H_i$ by increasing cost,
$(c_{i,0}, d_{i,0}), (c_{i,1}, d_{i,1}), \dots$, and define the
increment densities
\begin{equation}
\eta_i(k) \;=\; \frac{d_{i,k-1} - d_{i,k}}{c_{i,k} - c_{i,k-1}},
\qquad k \ge 1 .
\label{eq:density}
\end{equation}
Starting every item at its cheapest vertex, the marginal rule takes
the available increment of largest $\eta_i(k)$ while it fits
the remaining budget. Its stopped state is the assignment at the
first increment that does not fit, whose density is $\lambda$ and
whose cost and distortion drop are $(\Delta c, \Delta d)$.
The served schedule skips that increment and continues through the
remaining priority queue, taking later eligible increments that
fit. Its objective is therefore at or below that of the stopped
state. If no increment is refused, all hull increments are taken.

Restricting to the lower hull preserves each item's Lagrangian
minimum and makes successive increment densities nonincreasing,
as required by the marginal rule. It does not in general preserve
the discrete optimum. The certificate below bounds the served
schedule's additive objective gap relative to the original
discrete optimum.

\begin{proposition}[marginal rule and certificate]
\label{prop:certificate}
Let $P(\mathcal{B})$ be the optimum of Equation~\eqref{eq:alloc},
$x(\lambda)$ the assignment at the first refused increment (or
the final assignment if none is refused), and $\hat x$ the served
schedule. Let $b_{\mathrm{rem}} =
\mathcal{B} - \sum_i c_{i x_i(\lambda)}$
be the remaining budget. Set $\lambda = \Delta d/\Delta c$ at
the first refusal, and $\lambda = 0$ if no increment is refused.
With
\begin{equation}
g(\lambda) = \sum_i \min_{a \in H_i}
\big[ d_{ia} + \lambda c_{ia} \big]
- \lambda \mathcal{B},
\end{equation}
\begin{equation}
\begin{aligned}
g(\lambda) &\le P(\mathcal{B}) \le \sum_i d_{i \hat x_i} \\
&\le \sum_i d_{i x_i(\lambda)}
= g(\lambda) + \lambda b_{\mathrm{rem}}.
\end{aligned}
\end{equation}
If an increment with $\Delta d>0$ is refused, then
$\lambda b_{\mathrm{rem}} < \Delta d$.
If none is refused, the served schedule is optimal.
\end{proposition}
\begin{proof}
At the stop, every item minimizes $d+\lambda c$ on $H_i$
(Proposition~\ref{prop:marginal}), giving the identity.
Weak duality gives the lower bound. The served schedule is
feasible and only adds distortion-reducing increments to the
stopped state, giving the middle inequalities.
At a refusal, $b_{\mathrm{rem}}<\Delta c$ and
$\lambda=\Delta d/\Delta c$, hence
$\lambda b_{\mathrm{rem}}<\Delta d$ for $\Delta d>0$.
If no increment is refused, every item reaches its
minimum-distortion hull vertex, so the schedule is optimal.
\end{proof}

The certificate is additive. It bounds the gap by one refused hull
increment rather than summing rounding errors across items.
Its relative size depends on the total objective and the
magnitude of the refused increment. We evaluate it for each
served schedule. Among undominated operating points, the largest
certified relative upper bound on the proxy-optimality gap is
0.251\%. This certificate applies only to the solved surrogate,
not measured image quality.

\begin{figure}[t]
\centering
\includegraphics[width=\columnwidth]{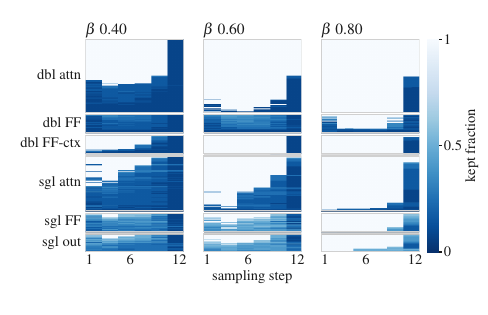}
\vspace{-10mm}
\caption{Rank fractions $r/r_{\max}$ selected by the joint allocation
at 12 steps for $\beta\in\{0.40,0.60,0.80\}$. Rows are the 418
projections grouped by family, and columns are sampling steps.
Light cells denote the original dense path rather than a
full-rank factorization.}
\label{fig:alloc}
\end{figure}

The allocation concentrates its rank reductions in the
rectangular feed-forward families and keeps attention mostly
dense at mild budgets (Figure~\ref{fig:alloc}).
Along the trajectory, it tends to assign lower ranks to later
steps, consistent with the decreasing $\sigma_s^2$ weight.
As the budget decreases, reductions extend to earlier steps.
None of these patterns is imposed by a rule.

This profile is consistent with, but does not establish the
cause of, the larger surrogate under-prediction at few steps
reported in Appendix~\ref{app:measured}.
At four or six steps, each update spans a wider trajectory
interval, so its rollout effect may exceed the fixed-state
weighting. Because the surrogate omits state propagation,
we treat this link as a hypothesis rather than a causal finding.

On the twelve tested full-trajectory schedules, the fixed-state
surrogate under-predicts the squared final clean-latent error
by factors of 1.24--2.50, and the measured and predicted values
have Spearman correlation 0.986. This evidence covers the tested schedules only.
The operating-set admission check uses measured end-to-end quality
and latency, so a schedule that scores well on the surrogate but
fails either measurement is excluded.

\begin{figure*}[t]
\centering
\includegraphics[width=\textwidth]{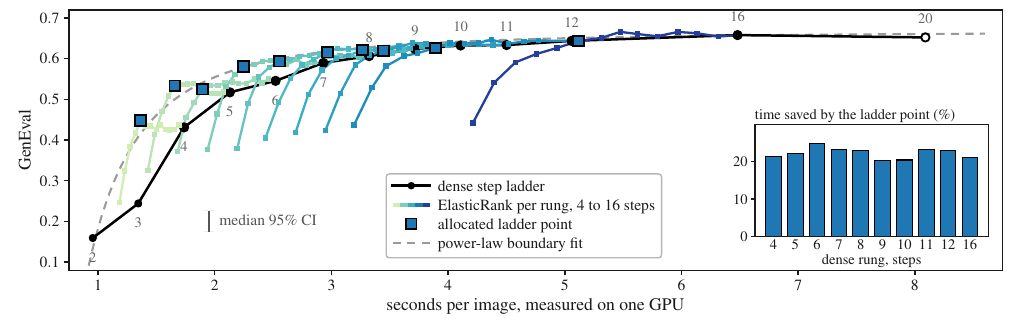}
\vspace{-7mm}
\caption{\geneval{} against seconds per image on one GPU.
Black, the dense step ladder at 2 to 12, 16 and 20 steps.
Shaded, the ElasticRank allocation per step count, lighter for
fewer steps. Squares, the allocated ladder, with the selected
ElasticRank point
at each dense rung's step count and the time saved shown
in the inset. Dashed, a power-law boundary fit.
Open markers indicate refit latency.}
\label{fig:sweep}
\end{figure*}

\subsection{Operating set and serving}
\label{sec:serving}
Solver outputs undergo offline quality and latency evaluation
before entering the serving menu. Allocated schedules and dense
rungs are scored on the full prompt set, with four samples per
prompt except for the 20-step rung, which uses one.
Latency is measured where available, with refit estimates used
for marked points. The admitted configurations form the
evaluated operating set, with benchmark quality and latency
values recorded in Appendix Table~\ref{tab:opset_full}.
The operating set includes the joint family and dense rungs.
The controller selects among these evaluated operating points.

Let $\mathcal{M}$ denote the operating set, with $Q_p$ the
offline-measured \geneval{} score and $L_p$ the measured or
refit latency of point $p$. Let $w_i$ be the queueing delay
of request $i$ at service, $\theta$ the relative deadline,
and $n$ the number of arrivals in the episode. The serving
simulator assigns $Q_{p_i}$ to each request completed on time.
Delivered quality per arrival is
\begin{equation}
\mathrm{qgoodput} \;=\; \frac{1}{n}
\sum_{i \,:\, \text{on time}} Q_{p_i}.
\label{eq:qgoodput}
\end{equation}
A pinned policy uses a fixed operating point $p$ for every
admitted request and sheds requests when the predicted
total request latency exceeds the deadline,
i.e., $w_i + L_p > \theta$.

The serving menu retains only operating points that are
undominated in benchmark quality and latency. We compare
this menu with the dense step ladder under identical
control logic in a single-GPU simulation that processes
one request at a time, using offline-benchmarked service
latencies. With nested factors resident on the GPU,
ranks can change between sampling steps without loading
another checkpoint, at microsecond-scale switching cost.

\section{Experiment Results}
\label{sec:results}
Figure~\ref{fig:sweep} shows the evaluated operating points
in the \geneval{}--latency plane, with refit latencies marked
separately. A server controlling only the sampling step count
is restricted to the dense step ladder. At every tested step
count, joint allocation offers a faster point without an
observed \geneval{} score decrease exceeding the reported
per-cell interval.

\textbf{Allocated ladder.} For each dense rung, we consider joint
schedules at the same step count with no greater latency.
We retain those whose \geneval{} scores lie within the median
reported 95\% per-cell interval of the highest-scoring candidate
and select the fastest. These points are the outlined squares
in Figure~\ref{fig:sweep}. At every tested rung, the selected
joint schedule is faster, without an observed \geneval{} score
decrease exceeding the reported per-cell interval. This shows
that rank and step count can be used together to expand the
quality--latency frontier. The inset reports the latency saved
at each rung.

\begin{figure*}[t]
\centering
\includegraphics[width=\textwidth]{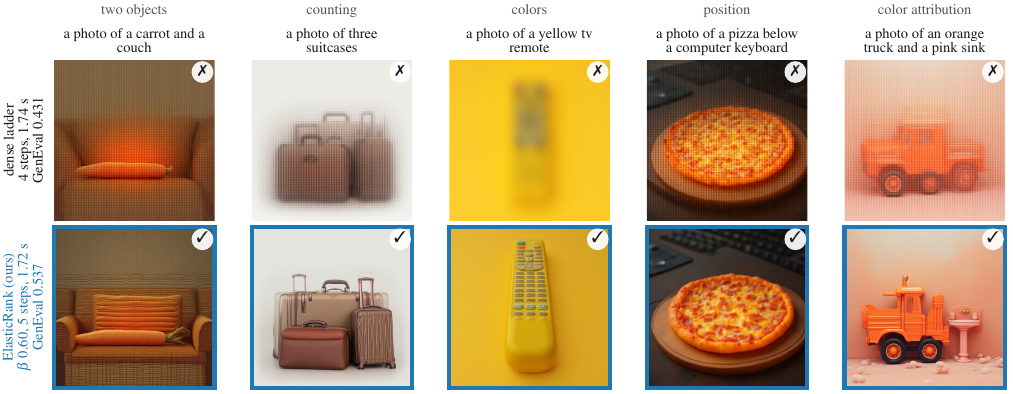}
\caption{Selected examples from five \geneval{} task families,
excluding single object. Dense four-step generation (top) is
compared with ElasticRank at five steps and $\beta=0.60$
(bottom, framed), at no greater latency.
Marks indicate the detector's verdicts on the images.}
\label{fig:qualitative}
\end{figure*}

Figure~\ref{fig:qualitative} compares the five-step joint schedule
at $\beta=0.60$ with a four-step dense rung of no lower latency
on five selected prompts. Each prompt was chosen where the joint
schedule passes the detector on at least three of four samples
and the dense rung on at most one. The dense failures in these
examples include incomplete renders, blur, grid artifacts, and
missing objects.

\begin{table}[]
\centering\footnotesize
\caption{Internal design ablations at 12 sampling steps.
Entries report ElasticRank's \geneval{} score and
baseline-minus-ElasticRank score differences
($\pm$ bootstrap standard deviation).}
\vspace{2mm}
\setlength{\tabcolsep}{3.5pt}
\begin{tabular}{ccccc}
\toprule
 & & \multicolumn{3}{c}{$\Delta$ vs. ElasticRank} \\
\cmidrule(lr){3-5}
$\beta$ & ElasticRank
& \begin{tabular}[b]{@{}c@{}}spectrum\\tail\end{tabular}
& \begin{tabular}[b]{@{}c@{}}flat step\\weight\end{tabular}
& \begin{tabular}[b]{@{}c@{}}proportional\\rule\end{tabular} \\
\midrule
0.40 & .529 & $-$.421{\scriptsize $\pm$.015} & $-$.200{\scriptsize $\pm$.013} & $-$.135{\scriptsize $\pm$.011} \\
0.50 & .606 & $-$.327{\scriptsize $\pm$.014} & $-$.098{\scriptsize $\pm$.011} & $-$.074{\scriptsize $\pm$.010} \\
0.60 & .626 & $-$.210{\scriptsize $\pm$.013} & $-$.046{\scriptsize $\pm$.010} & $-$.023{\scriptsize $\pm$.009} \\
0.70 & .638 & $-$.134{\scriptsize $\pm$.011} & $-$.011{\scriptsize $\pm$.009} & $-$.008{\scriptsize $\pm$.007} \\
0.80 & .647 & $-$.047{\scriptsize $\pm$.009} & $-$.007{\scriptsize $\pm$.008} & $+$.001{\scriptsize $\pm$.007} \\
\bottomrule
\end{tabular}
\label{tab:design_ablation}
\end{table}

\begin{figure}[t]
\centering
\includegraphics[width=\columnwidth]{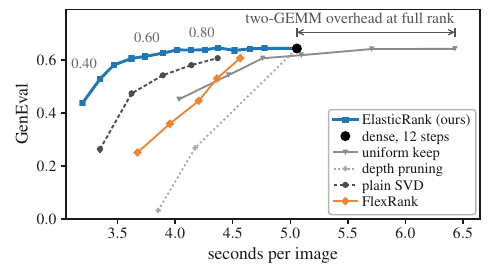}
\vspace{-10mm}
\caption{\geneval{} versus inference latency at 12 steps
for ElasticRank and comparison baselines.}
\label{fig:design_ablation}
\end{figure}

\textbf{Design ablation.} Table~\ref{tab:design_ablation}
evaluates three allocation variants at 12 sampling steps
under the same projection-latency budget.
Spectrum tail replaces measured velocity distortion with
whitened spectral-tail energy to test whether local
factorization error suffices for rank allocation.
Flat step weight removes the $\sigma_s^2$ factor to assess
the importance of noise-dependent weighting.
Proportional rule uses measured distortion and latency
to assign a fixed rank per module across sampling steps,
testing the joint allocation against a static heuristic.
Spectrum tail incurs the largest quality loss, while
the other two variants show larger gaps at tighter budgets.

Figure~\ref{fig:design_ablation} further compares
ElasticRank with plain SVD factors under the same
rank schedule, FlexRank~\cite{zaccone2026flexrank}
rank profiles without distillation, uniform keep,
and depth pruning. FlexRank profiles are selected
under parameter budgets rather than matched
inference latency.

\begin{figure}[t]
\centering
\includegraphics[width=0.95\columnwidth]{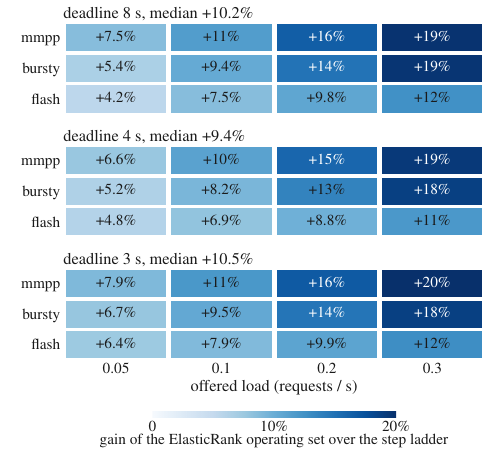}
\vspace{-2mm}
\caption{Relative gain in delivered quality per arrival
of the ElasticRank operating set over the dense step
ladder under identical deadline-aware selection with shedding.}
\label{fig:gridverdict}
\end{figure}

\textbf{External baselines.} Figure~\ref{fig:design_ablation}
includes a 12-step depth-pruning comparison based on
removing single-stream blocks. Separately, we evaluate
third-party depth-pruned checkpoints in
Appendix~\ref{app:baselines}. These checkpoints require
additional model storage and do not support runtime
depth adjustment within a checkpoint.
A third-party width mask leaves the optimized kernel path
and is slower than dense at its mildest level. Four-bit
quantization is also slower than dense on our tested library
path, which lacks dedicated quantization kernels. This does
not characterize ViDiT-Q's specialized implementation~\cite{zhao2024viditq}.
First-block caching targets a different cost and may complement
rank control, although we have not evaluated their combination.

\textbf{Serving grid.} The serving benchmark spans three
arrival-trace families, four offered loads, and three deadlines,
with five seeded one-hour episodes per cell. The simulated
clock advances using offline-benchmarked service latencies.
The same deadline-aware selection rule with shedding is applied
to both menus: the dense step ladder and the ElasticRank operating
set (Figure~\ref{fig:gridverdict}).

The ElasticRank menu improves delivered quality per arrival in all
36 cells, with a median gain of 10.0\%.
The additive-increase/multiplicative-decrease (AIMD) and
latency-target controllers also favor ElasticRank
in all 36 cells (Appendix~\ref{app:serving_bench}).
Gains tend to increase with offered load and vary little
with the deadline.
Held-out evaluations of per-cell policy selection and one
globally selected policy per menu are reported in
Appendix~\ref{app:heldout}.

\begin{table}[t]
\centering
\caption{Per-image latency for uniform keep across batch
sizes at 8 sampling steps and 1024-pixel resolution.
Parentheses indicate savings relative to dense.}
\vspace{2mm}
\label{tab:batch}
\small
\begin{tabular}{ccccc}
\toprule
 & \multicolumn{4}{c}{seconds per image $\downarrow$ (saving)} \\
\cmidrule(l){2-5}
batch & dense & keep 0.90 & keep 0.70 & keep 0.60 \\
\midrule
1 & 3.31 & 3.15 (5\%) & 2.88 (13\%) & 2.67 (19\%) \\
2 & 3.57 & 3.40 (5\%) & 3.07 (14\%) & 2.90 (19\%) \\
4 & 3.67 & 3.51 (4\%) & 3.18 (13\%) & 3.02 (18\%) \\
8 & 3.59 & 3.43 (4\%) & 3.14 (13\%) & 2.95 (18\%) \\
12 & 3.60 & 3.41 (5\%) & 3.12 (13\%) & 2.94 (18\%) \\
\bottomrule
\end{tabular}
\end{table}

\textbf{Batching.} Table~\ref{tab:batch} shows that
latency savings over dense remain nearly constant across
batch sizes, while batching provides little throughput
improvement at this resolution. Measurements use five
timed calls after two warmups. In separate mixed-batch
measurements, padding to the widest rank incurs
16--89\% overhead relative to grouping by rank, while
grouping differs by at most 7\% from serving requests
individually. These results support rank as a per-request
control alongside sampling step count.

\section{Discussion and Future Work}
\label{sec:boundary}
ElasticRank is most useful when reducing the dense step count
causes a sharp quality drop, while measured low-rank execution
provides additional latency savings despite the two-GEMM overhead.
The four-step FLUX.1-dev setting illustrates this opportunity,
whereas a checkpoint distilled toward single-step generation
shows little quality benefit from increasing the step count.
Comparing adjacent dense rungs helps identify where rank control
may offer a finer quality--latency trade-off.

\textbf{Where rank is cheap.} The solved schedules reduce ranks
most aggressively at later sampling steps and keep attention
nearly dense at mild budgets. Both patterns emerge from the
measured tables rather than imposed rules. The $\sigma_s^2$
weight discounts late-step velocity errors in the fixed-state
surrogate, while square attention projections require substantial
rank reduction before factored execution becomes faster than
dense. Rectangular feed-forward projections therefore account
for most of the observed latency savings. This suggests that
architectures with a larger feed-forward compute share may offer
greater opportunities for elastic rank control, subject to
runtime measurements.

\textbf{Proxy fidelity.} The fixed-state surrogate underestimates
final clean-latent error by factors of 1.24--2.50, yet the
predicted and measured errors have Spearman correlation 0.986
across the twelve tested schedules. This agreement supports
the surrogate as a useful allocation guide, although it does
not establish accurate ranking for unseen schedules. The
certificate bounds optimization error under the surrogate,
while offline quality and latency evaluation determines which
schedules enter the serving menu. The resulting menu improves
delivered quality per arrival under all three tested controllers,
indicating that expanding the available operating points can
benefit different serving policies.

\textbf{What the step count hides.} The same allocation objective
is used across step counts. At few steps, each sampling
update spans a larger trajectory interval, potentially
amplifying effects omitted by the fixed-state surrogate.
The operating set still improves on the dense step ladder,
motivating further investigation of step-count-dependent
trajectory effects in the allocation objective.

\textbf{Future work.} Several extensions follow from elastic
rank control. More adaptive serving policies could exploit
the expanded operating menu beyond the tested controllers.
Mid-request demotion could switch to a lower-cost schedule
between sampling steps without loading another checkpoint,
although its effect on final-image quality remains to be
evaluated. Rank-grouped batching is another direction,
motivated by the measured advantage of grouping over
padding mixed-rank batches reported in Section~\ref{sec:results}.
Further extensions include step-count-dependent distortion
weighting, adapting the surrogate to
$\epsilon$-parametrized transformers, and combining rank
control with cache-based skipping.

\section{Conclusion}
ElasticRank enables fine-grained quality--latency control
for diffusion transformer inference by complementing
step-count control with elastic rank allocation within
a single checkpoint. Activation-whitened factorization provides nested rank prefixes, while a latency-constrained allocator selects ranks across modules and sampling steps using calibrated velocity distortion. A certificate bounds the gap to the surrogate optimum, and offline evaluation screens the resulting schedules for quality and latency. On FLUX.1-dev, the resulting operating menu improves the observed quality--latency frontier over the dense step ladder and increases delivered quality per arrival under deadline-aware serving.
\label{sec:conclusionend}
\bibliographystyle{mlsys2025}
\AddToHookNext{env/thebibliography/begin}{\raggedright}
\bibliography{refs}


\clearpage
\appendix
\setcounter{figure}{0}\setcounter{table}{0}\setcounter{equation}{0}\setcounter{proposition}{0}
\renewcommand{\thefigure}{A\arabic{figure}}\renewcommand{\thetable}{A\arabic{table}}\renewcommand{\theequation}{A\arabic{equation}}\renewcommand{\theproposition}{A\arabic{proposition}}
\renewcommand*{\theHfigure}{appendix.\arabic{figure}}
\renewcommand*{\theHtable}{appendix.\arabic{table}}
\renewcommand*{\theHequation}{appendix.\arabic{equation}}
\renewcommand*{\theHproposition}{appendix.\arabic{proposition}}
\section{Experimental setup}
\label{app:setup}
\subsection{Models}
\begin{figure}[!htbp]
\centering
\includegraphics[width=0.9\columnwidth]{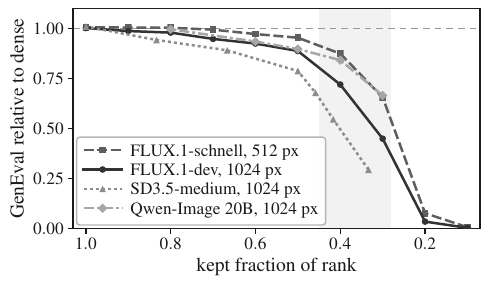}
\vspace{-5mm}
\caption{\geneval{} relative to each model's dense score under
uniform keep, across four models from three labs. The shaded
band marks kept fractions from 0.28 to 0.45, where quality
begins to decline across the tested models.}
\label{fig:cliff}
\end{figure}

All allocation and serving experiments use FLUX.1-dev.
The supplemental uniform-rank sweep in Figure~\ref{fig:cliff}
additionally evaluates FLUX.1-schnell, Qwen-Image, and
SD3.5-medium~\cite{flux2024,wu2025qwenimage,sd35}.

All image generation and latency measurements use a single
RTX PRO 6000 Blackwell GPU without concurrent workloads.
Models run in bfloat16 using diffusers 0.39, with factors
also stored in bfloat16.

\subsection{Measurement protocol}
\label{sec:protocol}
Four checks support the experimental protocol. The full-rank
baseline and offline validation are described below, while
step-axis and rank-axis qualifications are presented in
Appendix~\ref{app:rankqual}.

\textbf{Full-rank reference.}
For analyses that isolate rank-truncation effects, we use
the full-rank factored output as the reference.
Although full-rank factorization recovers the same linear
map algebraically, floating-point differences can alter
the sampling trajectory, particularly at few steps.
The main quality--latency comparisons instead use the
original dense model as the step-only baseline.

\textbf{Offline validation.}
Solver outputs enter the serving menu only after offline
quality evaluation. Each operating point is scored with
\geneval{} over the full prompt set, and its latency is
measured with the switching callback active or estimated
by the validated latency fit. This evaluation screens
schedules using observed quality and latency rather than
relying solely on the separable distortion surrogate of
Section~\ref{sec:alloc}.

\textbf{Latency constants.} Directly measured cell latencies are
medians of 15 isolated timing rounds.
Cells belonging to each curve are measured in shuffled
round-robin order to mitigate thermal drift.
Run-to-run variation is a few tenths of a percent. The shape
tables are timed at the twelve ranks of the 256 grid, which sets the
measurement cost. Of those twelve ranks 6.41 per module on average are
priced below the module's own dense call on FLUX.1-dev and enter the
program, and 3.28 out of six tested ranks on SD3.5-medium.
We use 64-aligned ranks to retain the fast kernel path,
since unaligned ranks cost about 1.4 times the next aligned
rank on the tested runtime.
Full rank measures 34 percent slower than
dense per denoising step, the blended whole-model break-even is
near keep 0.6, and per-step speedup reaches 1.9$\times$ at keep 0.1.
For points without direct latency measurements, we use the
refit $a+bS+cS\,\rho$, where $S$ is the step count and
$\rho$ is the schedule spend. The fit uses 45 measured
cells and has a residual of approximately 10 milliseconds.
One rank change costs 2.7 microseconds, and moving all
418 projections to a new schedule costs 887 microseconds.
Thus, reapplying a schedule at every sampling step costs
less than 1\% of the generation time.

\begin{table}[!htbp]
\centering\small
\caption{Arithmetic break-even fractions and measured latency crossings for representative FLUX.1-dev projection shapes.}
\label{tab:breakeven}
\vspace{2mm}
\setlength{\tabcolsep}{4pt}
\begin{tabular}{lcc}
\toprule
shape & arithmetic $\kappa^\star$ & measured crossing \\
\midrule
$3072\times3072$ & 0.500 & 0.44 \\
$12288\times3072$ & 0.800 & 0.83 \\
$15360\times3072$ & 0.833 & 0.85 \\
\bottomrule
\end{tabular}
\end{table}

\textbf{Calibration data.}
We estimate the input second moments $\Sigma_m$ using the
first 64 prompts from PartiPrompts~\citep{yu2022parti} at $512\times512$
resolution, including prompts labeled \textit{Basic}.
For each prompt, we run dense FLUX.1-dev for eight steps
and accumulate the input second moments over all tokens
in each module's stream in float64 (524,288 tokens per
module). We construct the distortion table separately
using the first two non-\textit{Basic} PartiPrompts at
$1024\times1024$ resolution, with 16 dense steps per
prompt. Neither calibration set overlaps the 553
\geneval{} evaluation prompts. Rebuilding the distortion
table using the next two non-\textit{Basic} prompts yields
a median Spearman correlation of $0.971$ (minimum
$0.787$) between module-wise distortion rankings across
the 72 rank--noise settings.

\textbf{Distortion table.}
We cache transformer inputs at steps 0, 3, 6, 9, 12,
and 15 of each dense 16-step run, corresponding to
noise levels
$\sigma\in\{1.00,0.93,0.84,0.71,0.51,0.17\}$.
The table covers 418 modules at the twelve ranks of the
measured grid and six noise levels, about thirty thousand cached-input
evaluations. For step $s$ of an $S$-step schedule, the allocator uses
the cached noise level indexed by $\lfloor 6s/S \rfloor$.
Its squared noise magnitude provides the distortion
weight in Equation~\eqref{eq:alloc}, up to a common constant. In the released
tables $D_m(r, \sigma)$ does not reach zero at full rank. The dense
option has zero distortion by definition.

\textbf{Memory.} Retaining the dense path alongside full-rank
factors increases resident pipeline memory from 33.8 GB
to 58.9 GB (1.74$\times$). However, truncating each module's
factors to the largest rank used by any served schedule
reduces factor storage from 25.10 GB to 8.56 GB.
With the dense path retained, total resident memory becomes
42.4 GB (1.25$\times$ the dense pipeline). The original
dense projection weights occupy 17.21 GB, and 24 of the
418 projections require no factored path in the served menu.

\textbf{Serving grid.} The benchmark spans three arrival-trace
families, four offered loads from 0.05 to 0.30 requests per
second, and deadlines of eight, four, and three seconds.
Each of the 36 cells is averaged over five seeded one-hour
episodes. Requests finishing after the episode ends count
as unserved.

\subsection{Scoring}
\label{app:scoring}
Quality is evaluated using \geneval{}~\cite{ghosh2023geneval}
on its full set of 553 prompts.
Allocated schedules, dense rungs up to 16 steps, the
design-ablation cells, the depth-pruning cells of
Figure~\ref{fig:design_ablation}, and uniform keep at
12 steps use four samples per prompt. The third-party
depth-pruned checkpoints at 4, 8 and 16 steps, uniform
keep at 4, 8 and 16 steps, and the 20-step dense rung
use one sample per prompt.

Uncertainty is estimated separately for each cell using
prompt-level bootstrap resampling, with prompts as the
independent units. Figures report the median per-cell
95\% interval width across the displayed cells.
Paired comparisons use matching prompts and seeds
with a task-stratified prompt bootstrap.
Small differences comparable to per-cell uncertainty
are treated as descriptive rather than established effects.

The original detector predates the GPU architecture used in
our experiments, and its compiled kernels silently return
zeros, producing plausible but incorrect scores. We rebuilt
the detector on a current runtime while preserving its
weights, configuration, and pre- and post-processing.
The incompatible compiled operator was replaced with
its reference implementation. We validated the rebuild
against CPU scoring over the full corpus, comparing
individual image-level verdicts. The two implementations
disagree on only 0.02\% of approximately 250,000 verdicts.
All reported \geneval{} scores use the rebuilt detector.

\section{Allocation details and proofs}
\label{app:allocdetails}
\subsection{The bound and the rule}
\label{app:guarantees}
Index the items of Equation~\eqref{eq:alloc} by
$i\in\{1,\ldots,N\}$, where $N=418\,S$ and each item
corresponds to a module-step pair $i=(m,s)$.
Let $\mathcal{O}_i=\mathcal{O}_m$ be its option set from
Equation~\eqref{eq:options}, including the dense option
$a=\denseopt$. For each $a\in\mathcal{O}_i$, define
$c_{ia}=c_m(a)/S>0$ and
$d_{ia}=\sigma_s^2 D_m(a,\sigma_s)^2\ge0$.
Recall that $\mathcal{B}=\beta\sum_m c_m(\denseopt)$
is the latency budget, and let $P(\mathcal{B})$ denote
the optimal value of Equation~\eqref{eq:alloc}.

\begin{proposition}[the relaxation bounds the program]
\label{prop:bound}
For every $\lambda \ge 0$,
\begin{equation}
g(\lambda) = \sum_{i}\ \min_{a \in \mathcal{O}_i}
\big[\, d_{ia} + \lambda c_{ia} \,\big] - \lambda \mathcal{B}
\;\le\; P(\mathcal{B}) .
\label{eq:weakduality}
\end{equation}
\end{proposition}

\begin{proof}
For any feasible $x$ and $\lambda\ge0$, the budget constraint gives
$\lambda(\sum_i c_{i x_i}-\mathcal{B})\le0$.
Adding this term cannot increase the objective.
Minimizing over all assignments, including infeasible ones,
can only lower the value further. The minimum separates
across items because the objective and total cost are additive
and the option sets $\mathcal{O}_i$ are independent.
\end{proof}

Equation~\eqref{eq:weakduality} replaces the coupled budget
constraint with $N$ independent itemwise minimizations,
yielding a lower bound on the discrete optimum.
The resulting assignment need not satisfy the original
budget constraint and, even when feasible, need not be optimal.

\begin{proposition}[discrete Lagrangian spend]
\label{prop:tight}
For each $\lambda\ge0$, let $z_i(\lambda)$ be an itemwise
minimizer of $d_{ia}+\lambda c_{ia}$ selected from the
vertices of the nonincreasing lower convex hull of
$\{(c_{ia},d_{ia}):a\in\mathcal{O}_i\}$.
Then $z(\lambda)$ is a valid discrete assignment and is
feasible whenever its total cost
$C(\lambda)=\sum_i c_{i z_i(\lambda)}$
does not exceed $\mathcal{B}$.
The spend $C(\lambda)$ is nonincreasing in $\lambda$
and takes only finitely many values. Consequently, there
need not exist a multiplier with $C(\lambda)=\mathcal{B}$,
and the dual bound need not equal the discrete optimum.
\end{proposition}

\begin{proof}
A linear objective over a convex hull attains its minimum
at a vertex, so an itemwise minimizer can be chosen from
the original options. For $\lambda_1<\lambda_2$, let
$a=z_i(\lambda_1)$ and $b=z_i(\lambda_2)$.
Optimality at the respective multipliers gives
\begin{equation*}
\begin{aligned}
d_{ia}+\lambda_1 c_{ia}
&\le d_{ib}+\lambda_1 c_{ib},\\
d_{ib}+\lambda_2 c_{ib}
&\le d_{ia}+\lambda_2 c_{ia}.
\end{aligned}
\end{equation*}
Adding them yields
$(\lambda_2-\lambda_1)(c_{ib}-c_{ia})\le0$,
so $C(\lambda)$ is nonincreasing. Since each option
set is finite, $C(\lambda)$ takes finitely many values
and need not equal $\mathcal{B}$.

A positive duality gap is possible. For one item with
options $(c,d)=(1,1)$ and $(2,0)$ and budget
$\mathcal{B}=1.5$, the discrete optimum is $P=1$,
whereas $\max_{\lambda\ge0}g(\lambda)=0.5$.
\end{proof}

\begin{proposition}[the hull carries the dual, and the marginal rule finds it]
\label{prop:marginal}
Let $H_i$ be the vertices of the lower convex hull of
$\{(c_{ia},d_{ia}):a\in\mathcal{O}_i\}$ along its
nonincreasing part, ordered by increasing cost, and let
$\eta_i(k)$ be the distortion reduction per unit cost
of its $k$th increment.
\begin{enumerate}
\item For every $\lambda\ge0$, the minimum in
Equation~\eqref{eq:weakduality} is attained on $H_i$,
so restricting the option sets to their hull vertices
preserves $g(\lambda)$.

\item The densities $\eta_i(k)$ decrease strictly with $k$.
Stop the marginal rule at the first increment that exceeds
the remaining budget, and set $\lambda$ to its density,
or $\lambda=0$ if no increment is refused.
The stopped assignment $x$ minimizes
$d_{i\cdot}+\lambda c_{i\cdot}$ on every $H_i$, and
\begin{equation}
g(\lambda)
= \sum_i d_{i x_i}
- \lambda\Big(\mathcal{B}-\sum_i c_{i x_i}\Big)
\le P(\mathcal{B}).
\label{eq:slackform}
\end{equation}

\item Continuing the rule after discarding the refused
increment yields a feasible served schedule $\hat{x}$.
Since only distortion-reducing increments are added,
\begin{equation*}
P(\mathcal{B})
\le \sum_i d_{i\hat{x}_i}
\le \sum_i d_{i x_i}.
\end{equation*}
Unlike the stopped assignment, the served schedule
need not minimize the Lagrangian for any multiplier.
Its objective therefore provides an upper bound,
not a dual lower bound.
\end{enumerate}
\end{proposition}

\begin{proof}
For the first claim, the linear functional
$(c,d)\mapsto d+\lambda c$, with $\lambda\ge0$,
attains its minimum at a vertex of the nonincreasing
lower convex hull. Thus restricting each option set
to $H_i$ preserves the dual function. Consecutive
hull vertices have strictly decreasing marginal
densities because collinear intermediate points
are excluded.

For the second claim, the queue processes eligible
increments in nonincreasing order of density.
At the first refusal, every item has taken all
increments with density strictly above $\lambda$
and none with density strictly below $\lambda$.
Increments at density $\lambda$ may be either
taken or left unselected. Since an increment of
density $\eta_i(k)$ changes $d+\lambda c$ by
$\Delta c_i(k)(\lambda-\eta_i(k))$, the stopped
assignment minimizes $d_{i\cdot}+\lambda c_{i\cdot}$
on every $H_i$. If no increment is refused,
$\lambda=0$ and every item reaches its
minimum-distortion vertex. Substituting these
minimizers into Equation~\eqref{eq:weakduality}
gives Equation~\eqref{eq:slackform}, and
Proposition~\ref{prop:bound} gives the inequality.

For the third claim, every purchased increment
fits the remaining budget, so the continued rule
returns a feasible assignment. It only adds
distortion-reducing increments, so its objective
cannot exceed that of the stopped state.
If an increment of density $\lambda'$ is refused
but a later increment of strictly lower density
is purchased, no multiplier can
justify both decisions, since leaving the former unselected requires
a multiplier at least $\lambda'$, while purchasing
the latter requires one no greater than its
density. Hence the continued assignment need
not be a Lagrangian minimizer.
\end{proof}

The served allocation remains discrete, so a duality
gap may exist. Its convex-hull relaxation is a linear
program satisfying strong duality. Thus the maximized
dual equals the relaxed optimum, which lower-bounds
the discrete optimum and the objective of the
served schedule.

\begin{proposition}[strong duality holds for the hull relaxation]
\label{prop:strongdual}
For each item $i$, let $(c_{i,k},d_{i,k})$,
$k=0,\ldots,K_i$, be the vertices of $H_i$
ordered by increasing cost. Define
\begin{equation}
\begin{aligned}
P_{\mathrm{LP}}(\mathcal{B})
= \min_{\theta\ge0}\quad
& \sum_i\sum_k \theta_{ik}d_{i,k}\\
\text{s.t.}\quad
& \sum_i\sum_k \theta_{ik}c_{i,k}
\le\mathcal{B},\\
& \sum_k\theta_{ik}=1
\quad \forall i.
\end{aligned}
\label{eq:lprelax}
\end{equation}
If $\mathcal{B}\ge\sum_i\min_k c_{i,k}$, then
\begin{equation}
\max_{\lambda\ge0}g(\lambda)
=P_{\mathrm{LP}}(\mathcal{B})
\le P(\mathcal{B}).
\label{eq:strongdual}
\end{equation}
A primal-dual pair $(\theta^\star,\lambda^\star)$
is optimal if and only if $\theta^\star$ is feasible,
$\lambda^\star\ge0$, positive weights
$\theta^\star_{ik}$ occur only at vertices minimizing
$d_{i,k}+\lambda^\star c_{i,k}$ on $H_i$, and
\begin{equation*}
\lambda^\star
\Big(\sum_{i,k}\theta^\star_{ik}c_{i,k}
-\mathcal{B}\Big)=0.
\end{equation*}
If an increment is refused, the stopped marginal
assignment with that increment added fractionally to
exhaust the remaining budget forms such an optimal
pair. If none is refused, the stopped assignment
is optimal with $\lambda^\star=0$.
\end{proposition}

\begin{proof}
The objective and constraints of
Equation~\eqref{eq:lprelax} are linear in $\theta$.
The budget covers rank-controlled projection calls.
Rank-independent work and runtime overhead are
excluded and measured separately in end-to-end latency.
The budget assumption ensures feasibility, and the
objective is bounded below by zero. Hence linear
programming strong duality gives equality and attainment
of the primal and dual optima.

Dualizing the budget constraint while retaining the
simplex constraints gives
\begin{equation*}
\sum_{i,k}\theta_{ik}
(d_{i,k}+\lambda c_{i,k})
-\lambda\mathcal{B}.
\end{equation*}
Minimization over each simplex selects a vertex
minimizing $d_{i,k}+\lambda c_{i,k}$.
By Proposition~\ref{prop:marginal}, this yields
the original dual function $g(\lambda)$.
Every original option is weakly dominated in cost
and distortion by a convex combination of vertices
of $H_i$. Thus every feasible discrete assignment
has a feasible relaxed counterpart with no greater
objective, proving $P_{\mathrm{LP}}\le P$.

The stated optimality conditions are the primal
feasibility, dual feasibility, itemwise minimization,
and complementary slackness conditions, which are
necessary and sufficient for this linear program.

Suppose an increment is refused. Let
$\lambda^\star$ be its density and let $s$ be the
remaining budget. By Proposition~\ref{prop:marginal},
the stopped assignment minimizes
$d_{i\cdot}+\lambda^\star c_{i\cdot}$ for every item.
The refused increment has cost $\Delta c>s$
and distortion reduction $\Delta d$, with
$\lambda^\star=\Delta d/\Delta c$.
Its two endpoint vertices therefore tie in the
Lagrangian objective. Assigning weight
$s/\Delta c$ to the next vertex and
$1-s/\Delta c$ to the current vertex preserves
itemwise minimization and exhausts the budget.
The resulting fractional assignment satisfies
all optimality conditions.

If no increment is refused, every item reaches
its minimum-distortion vertex. The stopped
assignment is therefore optimal for the relaxation
at $\lambda^\star=0$, and complementary slackness
holds even if some budget remains unspent.
\end{proof}

\begin{proposition}[the gap is bounded by one hull increment]
\label{prop:gap}
Let $x$ be the stopped assignment of
Proposition~\ref{prop:marginal}, and let
$s = \mathcal{B} - \sum_i c_{i x_i}$ be its unspent budget.
If an increment is refused, let $(\Delta c,\Delta d)$ denote
its cost and distortion reduction, set
$\lambda = \Delta d/\Delta c$, and define
$\Delta = \max_i \max_{k\ge 1}
(d_{i,k-1}-d_{i,k})$.
Then
\begin{equation}
\begin{aligned}
0 &\le P(\mathcal{B}) -
\max_{\lambda' \ge 0} g(\lambda') \\
&\le P(\mathcal{B}) - g(\lambda) \\
&\le \lambda s \le \Delta d \le \Delta .
\end{aligned}
\label{eq:gap}
\end{equation}
The inequality $\lambda s < \Delta d$ is strict when
$\Delta d>0$. If no increment is refused, take
$\lambda=0$. Then $P(\mathcal{B})=g(0)$,
and the optimality gap is zero.
\end{proposition}

\begin{proof}
The first two inequalities follow from
Proposition~\ref{prop:bound} and the definition of
the dual maximum. The stopped assignment $x$ is feasible,
so $P(\mathcal{B})\le\sum_i d_{i x_i}$.
Equation~\eqref{eq:slackform} gives
$\sum_i d_{i x_i}-g(\lambda)=\lambda s$.
The increment was refused, so $s<\Delta c$.
Since $\lambda=\Delta d/\Delta c$ and $\Delta d\ge0$,
we have $\lambda s\le\Delta d$, strictly when
$\Delta d>0$. The final inequality follows from
the definition of $\Delta$.
If no increment is refused, every item reaches
its minimum-distortion hull vertex, so the stopped
assignment is optimal and $g(0)=P(\mathcal{B})$.
\end{proof}

By Proposition~\ref{prop:strongdual}, the maximized dual
equals the convex-hull relaxation optimum. Thus
Equation~\eqref{eq:gap} bounds the integrality gap of
the discrete allocation by the distortion reduction of
a single hull increment. The multiple-choice knapsack
relaxation admits an optimal extreme-point solution
that splits at most one item between adjacent hull
vertices~\cite{sinha1979multiple,everett1963generalized}.
The served schedule only adds distortion-reducing
increments to the stopped state, so its objective
is no greater. Consequently, $\lambda s$ also
bounds the served schedule's gap to the discrete optimum.

\begin{table*}[!tp]
\centering
\caption{Full operating set on FLUX.1-dev, including the dense
step ladder (2--12, 16, and 20 steps) and joint allocation,
sorted by latency in three blocks. Shaded rows indicate
undominated points, and daggers mark refit latency estimates.}
\label{tab:opset_full}
\vspace{1mm}
\footnotesize
\setlength{\tabcolsep}{2.5pt}
\begin{tabular}[t]{lccc}
\toprule
point & $S$ & s $\downarrow$ & \geneval{} $\uparrow$ \\
\midrule
\ourrow \textbf{dense} & \textbf{2} & 0.96 & \textbf{.159} \\
\ourrow \textbf{ElasticRank $\beta$ 0.35} & \textbf{4} & 1.18 & \textbf{.246} \\
\ourrow \textbf{ElasticRank $\beta$ 0.40} & \textbf{4} & 1.23 & \textbf{.324} \\
\ourrow \textbf{ElasticRank $\beta$ 0.45} & \textbf{4} & 1.27 & \textbf{.384} \\
\ourrow \textbf{ElasticRank $\beta$ 0.50} & \textbf{4} & 1.32 & \textbf{.417} \\
dense & 3 & 1.34 & .244 \\
\ourrow \textbf{ElasticRank $\beta$ 0.55} & \textbf{4} & 1.37 & \textbf{.447} \\
ElasticRank $\beta$ 0.60 & 4 & 1.41 & .435 \\
ElasticRank $\beta$ 0.35 & 5 & 1.43 & .325 \\
ElasticRank $\beta$ 0.65 & 4 & 1.45 & .435 \\
ElasticRank $\beta$ 0.40 & 5 & 1.49 & .414 \\
ElasticRank $\beta$ 0.70 & 4 & 1.50 & .426 \\
ElasticRank $\beta$ 0.75 & 4 & 1.53 & .437 \\
\ourrow \textbf{ElasticRank $\beta$ 0.45} & \textbf{5} & 1.55 & \textbf{.470} \\
ElasticRank $\beta$ 0.80 & 4 & 1.58 & .426 \\
\ourrow \textbf{ElasticRank $\beta$ 0.50} & \textbf{5} & 1.60 & \textbf{.509} \\
ElasticRank $\beta$ 0.85 & 4 & 1.62 & .425 \\
ElasticRank $\beta$ 0.90 & 4 & 1.65 & .425 \\
\ourrow \textbf{ElasticRank $\beta$ 0.55} & \textbf{5} & 1.66 & \textbf{.533} \\
ElasticRank $\beta$ 0.35 & 6 & 1.68 & .372 \\
ElasticRank $\beta$ 0.95 & 4 & 1.70 & .437 \\
\ourrow \textbf{ElasticRank $\beta$ 0.60} & \textbf{5} & 1.72 & \textbf{.537} \\
dense & 4 & 1.74 & .431 \\
ElasticRank $\beta$ 0.40 & 6 & 1.75 & .456 \\
\ourrow \textbf{ElasticRank $\beta$ 0.65} & \textbf{5} & 1.77 & \textbf{.537} \\
\ourrow \textbf{ElasticRank $\beta$ 0.70} & \textbf{5} & 1.82 & \textbf{.539} \\
ElasticRank $\beta$ 0.45 & 6 & 1.82 & .492 \\
ElasticRank $\beta$ 0.75 & 5 & 1.88 & .529 \\
ElasticRank $\beta$ 0.50 & 6 & 1.89 & .525 \\
ElasticRank $\beta$ 0.80 & 5 & 1.93 & .523 \\
ElasticRank $\beta$ 0.35 & 7 & 1.94 & .377 \\
ElasticRank $\beta$ 0.55 & 6 & 1.96 & .534 \\
ElasticRank $\beta$ 0.85 & 5 & 1.98 & .514 \\
ElasticRank $\beta$ 0.40 & 7 & 2.02 & .464 \\
ElasticRank $\beta$ 0.60 & 6 & 2.03 & .534 \\
ElasticRank $\beta$ 0.90 & 5 & 2.03 & .514 \\
ElasticRank $\beta$ 0.95 & 5 & 2.08 & .519 \\
\ourrow \textbf{ElasticRank $\beta$ 0.65} & \textbf{6} & 2.09 & \textbf{.540} \\
ElasticRank $\beta$ 0.45 & 7 & 2.10 & .532 \\
dense & 5 & 2.13 & .517 \\
\ourrow \textbf{ElasticRank $\beta$ 0.70} & \textbf{6} & 2.15 & \textbf{.543} \\
\ourrow \textbf{ElasticRank $\beta$ 0.50} & \textbf{7} & 2.17 & \textbf{.561} \\
ElasticRank $\beta$ 0.35 & 8 & 2.19 & .379 \\
ElasticRank $\beta$ 0.75 & 6 & 2.21 & .539 \\
\ourrow \textbf{ElasticRank $\beta$ 0.55} & \textbf{7} & 2.25 & \textbf{.580} \\
ElasticRank $\beta$ 0.80 & 6 & 2.27 & .539 \\
ElasticRank $\beta$ 0.40 & 8 & 2.29 & .490 \\
\ourrow \textbf{ElasticRank $\beta$ 0.60} & \textbf{7} & 2.34 & \textbf{.586} \\
\bottomrule
\end{tabular}
\hfill
\begin{tabular}[t]{lccc}
\toprule
point & $S$ & s $\downarrow$ & \geneval{} $\uparrow$ \\
\midrule
ElasticRank $\beta$ 0.85 & 6 & 2.34 & .550 \\
ElasticRank $\beta$ 0.45 & 8 & 2.38 & .554 \\
ElasticRank $\beta$ 0.90 & 6 & 2.40 & .540 \\
\ourrow \textbf{ElasticRank $\beta$ 0.65} & \textbf{7} & 2.41 & \textbf{.593} \\
ElasticRank $\beta$ 0.35 & 9 & 2.43 & .405 \\
ElasticRank $\beta$ 0.95 & 6 & 2.46 & .550 \\
ElasticRank $\beta$ 0.50 & 8 & 2.47 & .579 \\
\ourrow \textbf{ElasticRank $\beta$ 0.70} & \textbf{7} & 2.48 & \textbf{.596} \\
dense & 6 & 2.52 & .545 \\
ElasticRank $\beta$ 0.75 & 7 & 2.54 & .593 \\
ElasticRank $\beta$ 0.40 & 9 & 2.55 & .492 \\
ElasticRank $\beta$ 0.55 & 8 & 2.56 & .594 \\
ElasticRank $\beta$ 0.80 & 7 & 2.62 & .586 \\
\ourrow \textbf{ElasticRank $\beta$ 0.60} & \textbf{8} & 2.65 & \textbf{.598} \\
ElasticRank $\beta$ 0.45 & 9 & 2.65 & .552 \\
ElasticRank $\beta$ 0.35 & 10 & 2.69 & .418 \\
ElasticRank $\beta$ 0.85 & 7 & 2.70 & .597 \\
\ourrow \textbf{ElasticRank $\beta$ 0.65} & \textbf{8} & 2.73 & \textbf{.605} \\
ElasticRank $\beta$ 0.50 & 9 & 2.75 & .584 \\
ElasticRank $\beta$ 0.90 & 7 & 2.78 & .584 \\
ElasticRank $\beta$ 0.40 & 10 & 2.80 & .512 \\
\ourrow \textbf{ElasticRank $\beta$ 0.70} & \textbf{8} & 2.81 & \textbf{.608} \\
ElasticRank $\beta$ 0.55 & 9 & 2.85 & .598 \\
ElasticRank $\beta$ 0.95 & 7 & 2.86 & .590 \\
\ourrow \textbf{ElasticRank $\beta$ 0.75} & \textbf{8} & 2.90 & \textbf{.613} \\
ElasticRank $\beta$ 0.45 & 10 & 2.92 & .572 \\
dense & 7 & 2.93 & .590 \\
ElasticRank $\beta$ 0.35 & 11 & 2.95 & .423 \\
\ourrow \textbf{ElasticRank $\beta$ 0.60} & \textbf{9} & 2.96 & \textbf{.616} \\
ElasticRank $\beta$ 0.80 & 8 & 2.98 & .606 \\
ElasticRank $\beta$ 0.50 & 10 & 3.04 & .600 \\
\ourrow \textbf{ElasticRank $\beta$ 0.65} & \textbf{9} & 3.05 & \textbf{.625} \\
ElasticRank $\beta$ 0.85 & 8 & 3.07 & .608 \\
ElasticRank $\beta$ 0.40 & 11 & 3.08 & .515 \\
ElasticRank $\beta$ 0.70 & 9 & 3.15 & .623 \\
ElasticRank $\beta$ 0.55 & 10 & 3.15 & .608 \\
ElasticRank $\beta$ 0.90 & 8 & 3.16 & .608 \\
ElasticRank $\beta$ 0.35 & 12 & 3.19 & .437 \\
ElasticRank $\beta$ 0.45 & 11 & 3.20 & .585 \\
ElasticRank $\beta$ 0.75 & 9 & 3.23 & .623 \\
ElasticRank $\beta$ 0.95 & 8 & 3.24 & .603 \\
ElasticRank $\beta$ 0.60 & 10 & 3.27 & .621 \\
dense & 8 & 3.32 & .606 \\
ElasticRank $\beta$ 0.80 & 9 & 3.32 & .621 \\
ElasticRank $\beta$ 0.50 & 11 & 3.33 & .609 \\
ElasticRank $\beta$ 0.40 & 12 & 3.35 & .529 \\
ElasticRank $\beta$ 0.65 & 10 & 3.38 & .622 \\
ElasticRank $\beta$ 0.85 & 9 & 3.42 & .618 \\
\bottomrule
\end{tabular}
\hfill
\begin{tabular}[t]{lccc}
\toprule
point & $S$ & s $\downarrow$ & \geneval{} $\uparrow$ \\
\midrule
ElasticRank $\beta$ 0.55 & 11 & 3.45 & .619 \\
ElasticRank $\beta$ 0.45 & 12 & 3.47 & .582 \\
\ourrow \textbf{ElasticRank $\beta$ 0.70} & \textbf{10} & 3.48 & \textbf{.628} \\
ElasticRank $\beta$ 0.90 & 9 & 3.52 & .614 \\
\ourrow \textbf{ElasticRank $\beta$ 0.60} & \textbf{11} & 3.58 & \textbf{.628} \\
\ourrow \textbf{ElasticRank $\beta$ 0.75} & \textbf{10} & 3.58 & \textbf{.632} \\
ElasticRank $\beta$ 0.95 & 9 & 3.62 & .621 \\
ElasticRank $\beta$ 0.50 & 12 & 3.62 & .606 \\
ElasticRank $\beta$ 0.80 & 10 & 3.67 & .624 \\
\ourrow \textbf{ElasticRank $\beta$ 0.65} & \textbf{11} & 3.70 & \textbf{.639} \\
dense & 9 & 3.72 & .624 \\
ElasticRank $\beta$ 0.55 & 12 & 3.74 & .613 \\
ElasticRank $\beta$ 0.85 & 10 & 3.78 & .631 \\
ElasticRank $\beta$ 0.70 & 11 & 3.81 & .637 \\
ElasticRank $\beta$ 0.90 & 10 & 3.89 & .630 \\
ElasticRank $\beta$ 0.60 & 12 & 3.89 & .626 \\
ElasticRank $\beta$ 0.75 & 11 & 3.92 & .634 \\
ElasticRank $\beta$ 0.95 & 10 & 4.00 & .633 \\
ElasticRank $\beta$ 0.65 & 12 & 4.02 & .638 \\
ElasticRank $\beta$ 0.80 & 11 & 4.03 & .635 \\
dense & 10 & 4.11 & .632 \\
ElasticRank $\beta$ 0.70 & 12 & 4.14 & .638 \\
ElasticRank $\beta$ 0.85 & 11 & 4.15 & .634 \\
ElasticRank $\beta$ 0.35 & 16 & 4.21 & .442 \\
ElasticRank $\beta$ 0.75 & 12 & 4.26 & .639 \\
ElasticRank $\beta$ 0.90 & 11 & 4.26 & .635 \\
\ourrow \textbf{ElasticRank $\beta$ 0.80} & \textbf{12} & 4.37 & \textbf{.647} \\
ElasticRank $\beta$ 0.95 & 11 & 4.38 & .633 \\
ElasticRank $\beta$ 0.40 & 16 & 4.40 & .541 \\
dense & 11 & 4.50 & .633 \\
ElasticRank $\beta$ 0.85 & 12 & 4.52 & .636 \\
ElasticRank $\beta$ 0.45 & 16 & 4.58 & .591 \\
ElasticRank $\beta$ 0.90 & 12 & 4.65 & .643 \\
ElasticRank $\beta$ 0.50 & 16 & 4.76 & .612 \\
ElasticRank $\beta$ 0.95 & 12 & 4.78 & .644 \\
dense & 12 & 4.88 & .644 \\
ElasticRank $\beta$ 0.55 & 16 & 4.93 & .626 \\
ElasticRank $\beta$ 0.60 & 16 & 5.12 & .643 \\
\ourrow \textbf{ElasticRank $\beta$ 0.65} & \textbf{16} & 5.31 & \textbf{.651} \\
\ourrow \textbf{ElasticRank $\beta$ 0.70} & \textbf{16} & 5.48 & \textbf{.666} \\
ElasticRank $\beta$ 0.75 & 16 & 5.62 & .661 \\
ElasticRank $\beta$ 0.80 & 16 & 5.79 & .655 \\
ElasticRank $\beta$ 0.85 & 16 & 5.97 & .666 \\
ElasticRank $\beta$ 0.90 & 16 & 6.13 & .662 \\
ElasticRank $\beta$ 0.95 & 16 & 6.31 & .654 \\
dense & 16 & 6.48 & .658 \\
dense & 20 & 8.09$^\dagger$ & .652 \\
\bottomrule
\end{tabular}

\end{table*}

\begin{proposition}[termination and complexity]
\label{prop:complexity}
The marginal rule terminates in
\begin{equation*}
O\left(
\sum_i |\mathcal{O}_i|\log|\mathcal{O}_i|
+\left(N+\sum_i|H_i|\right)\log N
\right)
\end{equation*}
time, using $O(\sum_i|H_i|)$ space for the
constructed hulls and priority queue, excluding
the input option arrays and sorting workspace.
\end{proposition}

\begin{proof}
Constructing each lower hull requires sorting
$|\mathcal{O}_i|$ options followed by a linear scan,
taking $O(|\mathcal{O}_i|\log|\mathcal{O}_i|)$ time.
The priority queue holds at most one eligible increment
per item, so its size is at most $N$. Each extracted
increment is processed once, and an accepted increment
enqueues at most one successor. Since item $i$ has
$|H_i|-1$ increments, the total number of queue
operations is $O(N+\sum_i|H_i|)$, each costing
$O(\log N)$. The finite number of increments also
ensures termination. Storing the hulls and priority
queue requires $O(\sum_i|H_i|)$ space.
\end{proof}

\subsection{Proofs of the body propositions}
\label{app:proofs}

\begin{proof}[Proof of Proposition~\ref{prop:nesting}]
Write
$M=W_m\widetilde{\Sigma}_m^{1/2}
=U_m\mathrm{diag}(s_m)Q_m^\top$.
Since $\widetilde{\Sigma}_m$ is positive definite,
$BA\widetilde{\Sigma}_m^{1/2}$ ranges over all matrices
of rank at most $r$ as $BA$ ranges over rank-$r$
factorizations. Thus
\begin{equation}
\begin{aligned}
&\|(W_m-BA)\widetilde{\Sigma}_m^{1/2}\|_F
=\|M-BA\widetilde{\Sigma}_m^{1/2}\|_F.
\end{aligned}
\label{eq:nesting-proof}
\end{equation}
The right-hand side is minimized, by the Eckart--Young theorem,
at the truncated SVD
$U_{m,:r}\mathrm{diag}(s_{m,:r})Q_{m,:r}^\top$.
Mapping back through $\widetilde{\Sigma}_m^{-1/2}$
yields $B_{m,:r}A_{m,:r}$ using the factors in
Equations~\eqref{eq:factor-B} and~\eqref{eq:factor-A}.
These factors are shared across ranks, and subtracting
consecutive prefixes gives Equation~\eqref{eq:nested}.
\end{proof}

\begin{proof}[Proof of Proposition~\ref{prop:certificate}]
By Proposition~\ref{prop:marginal}, the stopped
assignment $x(\lambda)$ minimizes the itemwise
Lagrangian, giving
$\sum_i d_{i x_i(\lambda)}
=g(\lambda)+\lambda b_{\mathrm{rem}}$.
Weak duality (Proposition~\ref{prop:bound}) gives
$g(\lambda)\le P(\mathcal{B})$.
The served schedule is feasible and only adds
distortion-reducing increments to the stopped state,
so
\begin{equation}
\begin{aligned}
P(\mathcal{B})
&\le \sum_i d_{i\hat{x}_i}\\
&\le \sum_i d_{i x_i(\lambda)}.
\end{aligned}
\label{eq:certificate-proof}
\end{equation}
If an increment is refused,
$b_{\mathrm{rem}}<\Delta c$ and
$\lambda=\Delta d/\Delta c$, hence
$\lambda b_{\mathrm{rem}}<\Delta d$
when $\Delta d>0$.
If no increment is refused, $\lambda=0$
and every item reaches its minimum-distortion hull
vertex, so the served schedule is optimal.
\end{proof}

\subsection{Surrogate validation}
\label{app:measured}
The clamped whitened objective of Equation~\eqref{eq:whitened}
has a closed-form rank-$r$ residual given by the discarded
spectral tail. However, this module-local reconstruction
error does not directly measure its effect on the network's
predicted velocity. ElasticRank therefore uses the measured
velocity distortion $D_m(r,\sigma)$.

The allocation objective sums individual fixed-state
squared perturbations, omitting the cross terms in
Equation~\eqref{eq:cross-decomposition}. It also
approximates interactions among simultaneously modified
modules and ignores state propagation through the sampler.
We assess these approximations by comparing the surrogate
predictions with realized errors from full sampling
trajectories. The same clean-latent-based objective is
applied across all step counts, without fitted
step-count-specific weights.

\textbf{Full-trajectory validation.} We evaluate twelve joint
schedules across four step counts (4, 8, 12, and 16) and
three budgets on eight \geneval{} prompts using their
corresponding seeds. We compare the squared error of the
final clean-latent estimate against the dense reference
with the prediction from the fixed-state surrogate
(Table~\ref{tab:additivity}).
Across these twelve schedules, realized errors exceed the
fixed-state predictions by factors of 1.24--2.50.
This discrepancy may arise from omitted cross terms,
interactions among modified modules, and state propagation.
The experiment does not isolate these contributions or
establish a general error bound. Nevertheless, predicted
and measured errors are strongly rank-correlated
(Spearman $0.986$), with identical budget rankings
within each step count. These results support the surrogate
as an empirical allocation guide but do not establish
ranking accuracy for unseen schedules or allocations
at matched latency budgets. The final-latent and last-step
clean-latent errors agree within 0.3\%.

\begin{table}[!htbp]
\centering
\caption{Full-trajectory validation of twelve joint schedules
on eight \geneval{} prompts at 1024 pixels, averaged over
the corresponding seeds. Measured is the squared error
of the final clean-latent estimate relative to dense,
and predicted is the fixed-state surrogate estimate.
The ratio is measured over predicted. The surrogate
underestimates the observed errors but shows strong
rank correlation across the tested schedules.}
\label{tab:additivity}
\vspace{2mm}
\small
\begin{tabular}{ccrrc}
\toprule
$S$ & $\beta$ & measured & predicted & ratio \\
\midrule
4 & 0.40 & 83333 & 34333 & 2.43 \\
4 & 0.60 & 32245 & 13405 & 2.41 \\
4 & 0.80 & 4804 & 3869 & 1.24 \\
8 & 0.40 & 126424 & 57882 & 2.18 \\
8 & 0.60 & 39159 & 21048 & 1.86 \\
8 & 0.80 & 12530 & 5009 & 2.50 \\
12 & 0.40 & 161511 & 77840 & 2.07 \\
12 & 0.60 & 43568 & 27636 & 1.58 \\
12 & 0.80 & 12387 & 6215 & 1.99 \\
16 & 0.40 & 181353 & 111878 & 1.62 \\
16 & 0.60 & 74182 & 40755 & 1.82 \\
16 & 0.80 & 20303 & 9763 & 2.08 \\
\bottomrule
\end{tabular}

\vspace{4pt}
\begin{tabular}{lc}
\toprule
diagnostic & result \\
\midrule
Spearman, all 12 schedules & 0.986 \\
Spearman, within each step count & 1.000 \\
\midrule
final-latent vs. last-step $\xhat$ error & within 0.3\% \\
\bottomrule
\end{tabular}
\end{table}

\subsection{Second-order interpretation of the whitened objective}
\label{app:kfac}
Under a local quadratic approximation, the curvature
of a module can be approximated by a Kronecker-factored
matrix $H_m \approx \Sigma_m^{\text{out}} \otimes \Sigma_m$,
as in K-FAC~\cite{martens2015optimizing}. Neglecting the
first-order term, the resulting quadratic loss surrogate
for replacing $W_m$ by $BA$ is
\begin{equation}
\Delta\mathcal{L}_{\mathrm{quad}} \;\approx\; \tfrac{1}{2}\,
\big\|(\Sigma_m^{\text{out}})^{1/2} (W_m - BA)\,
\Sigma_m^{1/2}\big\|_F^2 .
\label{eq:kfac}
\end{equation}
Our forward-only calibration does not estimate the
output-side curvature factor. Setting
$\Sigma_m^{\text{out}}=I$ and replacing the input
metric $\Sigma_m$ by its clamped counterpart
$\widetilde{\Sigma}_m$ recovers the regularized
one-sided objective of Equation~\eqref{eq:whitened},
up to the constant factor $1/2$. Without clamping,
the same substitution yields the raw activation-weighted
reconstruction objective. This provides a second-order
interpretation of the input weighting, rather than
a guarantee on the actual task-loss change.

\section{Serving study}
\label{app:serving}
\subsection{Benchmark and policies}
\label{app:serving_bench}
\textbf{Benchmark design.} We evaluate the serving grid of
Appendix~\ref{app:setup} using Equation~\eqref{eq:qgoodput}
on a simulated clock driven by offline-benchmarked service
latencies. No online serving prototype is evaluated.
The policy portfolio includes pinned and adaptive controllers.
Each controller is evaluated on two menus, the dense step
ladder and the ElasticRank operating set. Shedding rejects
a request when its predicted queueing plus service time
exceeds the deadline. Without shedding, late requests
still consume server capacity.

The main comparison applies identical deadline-aware selection
logic with shedding to both menus. Table~\ref{tab:samectrl}
extends this paired comparison to AIMD and latency-target
controllers. Held-out evaluations of per-cell policy
selection and one globally selected policy per menu
are reported in Appendix~\ref{app:heldout}.

\begin{table}[!htbp]
\centering\small
\caption{Relative gain in delivered quality per arrival
from the ElasticRank operating set over the dense step ladder,
using identical controllers on both menus. Results cover
36 serving conditions, each averaged over five seeded
one-hour episodes.}
\label{tab:samectrl}
\vspace{2mm}
\setlength{\tabcolsep}{4pt}
\begin{tabular}{lcc}
\toprule
controller & cells ahead & median gain \\
\midrule
deadline-aware selection + shed & 36/36 & $+10.0\%$ \\
AIMD + shed & 36/36 & $+23.2\%$ \\
latency-target + shed & 36/36 & $+6.6\%$ \\
\bottomrule
\end{tabular}
\end{table}

\subsection{Held-out evaluation}
\label{app:heldout}
\textbf{Held-out policy check.}
Policies are selected on development seeds 0--2 and evaluated
on held-out seeds 3--4. Table~\ref{tab:heldout} reports
per-cell policy selection and a single policy selected
per menu across all serving conditions. In the latter
comparison, the dense ladder uses a step-count controller
with shedding, while ElasticRank uses a fixed joint schedule
($\beta=0.55$, five steps).

\begin{table}[!htbp]
\centering
\caption{Held-out relative gain in delivered quality per arrival
for per-cell and global policy selection. Policies are selected
on development seeds 0--2 and evaluated on held-out seeds 3--4.
The per-cell setting allows condition-specific policy selection,
whereas the global setting uses one policy per menu across all
36 serving conditions. Gains and ranges are expressed in percent.}
\label{tab:heldout}
\vspace{2mm}
\small
\setlength{\tabcolsep}{3pt}
\begin{tabular}{lcc}
\toprule
selection & cells ahead & median gain (range) \\
\midrule
per-cell & 36/36 & $+11.6\%$ ($+4.6$ to $+29.3$) \\
one policy/side & 28/36 & $+14.1\%$ ($-8.5$ to $+63.1$) \\
\bottomrule
\end{tabular}
\end{table}

\section{Quality evidence}
\label{app:results}
\subsection{Step- and rank-axis qualification}
\label{app:rankqual}
\textbf{Step-axis qualification.}
We compare adjacent dense step rungs using paired bootstrap
intervals. On FLUX.1-dev and SD3.5-medium, adjacent rungs
up to 16 steps separate with intervals that exclude zero.
On FLUX.1-schnell, none of the five evaluated metric
families shows a consistent improvement with step count,
although a convergence diagnostic confirms that generated
samples continue to change. Thus, step count does not
provide a reliable quality ordering for this checkpoint.

\begin{figure}[!htbp]
\centering
\includegraphics[width=0.8\columnwidth]{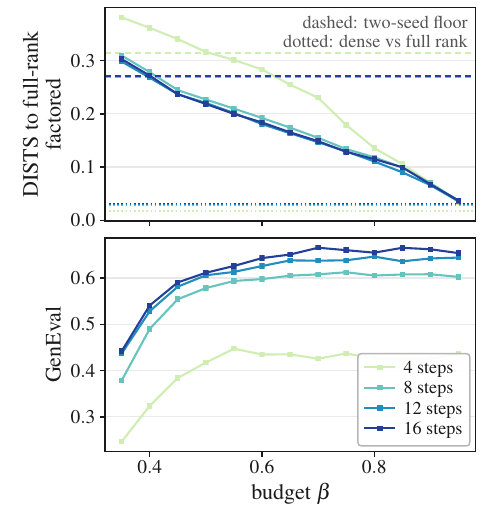}
\vspace{-5mm}
\caption{DISTS relative to the full-rank factored output
(top) and \geneval{} versus budget (bottom) for ElasticRank
allocations at 4, 8, 12, and 16 steps. Dashed lines indicate
the two-seed sampling reference. DISTS decreases with
increasing budget, while \geneval{} changes little
above $\beta\approx0.55$.}
\label{fig:rankqual}
\end{figure}

\textbf{Rank-axis qualification.}
Nested prefixes order rank by construction, but metrics need not follow
that order. We report all tested metrics. On a uniform rank sweep, an
aesthetic predictor decreases at every rung, preference and contrastive
scores resolve only one rung, and a VQA-based score is anti-monotone over
most of the ladder.
For the joint cells, we compute DISTS~\cite{ding2020dists}
against the full-rank factored output at the same step count and seed.
We compare it with the two-seed sampling floor and the dense-to-full-rank
distance. Figure~\ref{fig:rankqual} reports these comparisons.

\subsection{External baselines in detail}
\label{app:baselines}
We evaluate all baselines directly using our prompt set,
inference pipeline, and timing harness rather than quoting
published scores or latencies. Sampling counts and
implementation-specific kernel optimizations differ
across baselines, as detailed below.

\begin{table}[!htbp]
\centering
\caption{Two third-party depth-pruned FLUX.1-dev checkpoints,
each distilled after reducing nineteen double-stream blocks
to eight (top). Bottom, paired \geneval{} differences between
checkpoint A and the nearest ElasticRank schedule in latency.
Differences are ElasticRank minus A, evaluated on sample zero
of each prompt.}
\label{tab:trained}
\vspace{2mm}
\small
\begin{tabular}{lccc}
\toprule
method & steps & seconds $\downarrow$ & \geneval{} $\uparrow$ \\
\midrule
depth-pruned ckpt A & 4 & 1.35 & .388 \\
depth-pruned ckpt A & 8 & 2.56 & .568 \\
depth-pruned ckpt A & 16 & 5.04 & .602 \\
depth-pruned ckpt B & 4 & 1.40 & .122 \\
depth-pruned ckpt B & 8 & 2.61 & .344 \\
depth-pruned ckpt B & 16 & 5.14 & .488 \\
\bottomrule
\end{tabular}
\vspace{4pt}
\setlength{\tabcolsep}{3pt}
\begin{tabular}{clcc}
\toprule
$S$ & ElasticRank partner & $\Delta$ vs A & 95\% CI \\
\midrule
4 & $\beta$ 0.55, 4 steps & $+$.080 & [$+$.048, $+$.113] \\
8 & $\beta$ 0.55, 8 steps & $+$.042 & [$+$.009, $+$.076] \\
16 & $\beta$ 0.60, 16 steps & $+$.038 & [$+$.006, $+$.070] \\
\bottomrule
\end{tabular}
\end{table}

\textbf{Trained checkpoints.}
The two third-party depth-pruned checkpoints in
Table~\ref{tab:trained} require separate model weights and
do not permit runtime changes to the pruned depth.
Despite sharing the same reduced topology, their quality
differs substantially. We therefore report their measured
performance as individual checkpoint results rather than
generalizing to depth-pruning or distillation methods.
Against checkpoint A, the nearest joint allocation in
latency achieves higher \geneval{} at all three tested
step counts. Task-stratified paired bootstrap intervals
exclude zero in each comparison.

\textbf{Depth pruning.}
The depth-pruning baseline in
Figure~\ref{fig:design_ablation} removes single-stream
blocks to approach each target budget in measured latency.
These configurations use four samples per prompt.

\textbf{Width pruning.}
The third-party width mask provides narrowed projections
and indices of retained output channels. We implement
each forward pass using a reduced-width matrix
multiplication followed by scattering into the original
output dimensions with zeros elsewhere. Unaligned widths
incur additional runtime overhead, while the tested
sparsities that reduce latency substantially degrade
\geneval{} quality.

\textbf{Quantization.}
Our four-bit measurements use the model library's
prebuilt kernels without a dedicated quantized GEMM
implementation. On FLUX.1-dev, this tested path is
slower than dense. This observation is specific to
our library integration and does not characterize
optimized quantization methods such as
ViDiT-Q~\cite{zhao2024viditq}, which uses specialized
quantized kernels and operator fusion absent from
our implementation.

\subsection{Design ablation}
\label{app:design_ablation}

We evaluate design alternatives at 12 sampling steps, as
reported in Table~\ref{tab:design_ablation} and
Figure~\ref{fig:design_ablation}.

The plain-SVD variant uses the same rank schedule as
ElasticRank but replaces the activation-whitened factors
with factors from an unwhitened SVD. The FlexRank
comparison uses rank profiles selected under parameter
budgets without its distillation stage. This comparison
evaluates rank allocation rather than the full distilled
FlexRank method, and does not enforce matched
inference latency. FlexRank latency is measured like
every other point in the figure.

The internal ablations compare three alternatives to
ElasticRank's allocation program.
Spectrum tail replaces measured velocity distortion with
the unnormalized discarded spectral energy
$E_m(r)=\sum_{j>r}s_{m,j}^2$ of the activation-whitened
decomposition. Its allocation cost is
$\sigma_s^2 E_m(r)$, with no per-module normalization.
Flat step weight sets $\sigma_s^2=1$ for all sampling
steps while retaining the measured distortion table.
The proportional rule uses measured distortion and latency
to assign one rank per module, held fixed across all
sampling steps. Its proportionality score uses the
minimum-rank distortion divided by latency per unit rank,
and a shared scaling factor is adjusted to meet the target
budget. Unlike ElasticRank, it does not use the
lower-hull marginal allocator.
All three variants use the same projection-latency
budget as ElasticRank. Their actual budget spends
differ from ElasticRank's by less than 0.5 ms per step, and
measured end-to-end latencies differ by at most 0.03 s.
Comparisons use matching prompts and seeds on the
same system. Reported deviations are computed from
paired score gaps using a task-stratified prompt
bootstrap over 2,212 same-seed image pairs.

\subsection{Qualitative outputs}
\label{app:qual}

\textbf{Pair selection.}
The qualitative comparisons illustrate selected cases where
joint allocation succeeds while a latency-matched dense
configuration fails. These examples are selected for
visualization and are not representative samples of
the evaluation distribution.

\begin{figure*}[!tp]
\centering
\includegraphics[width=\textwidth]{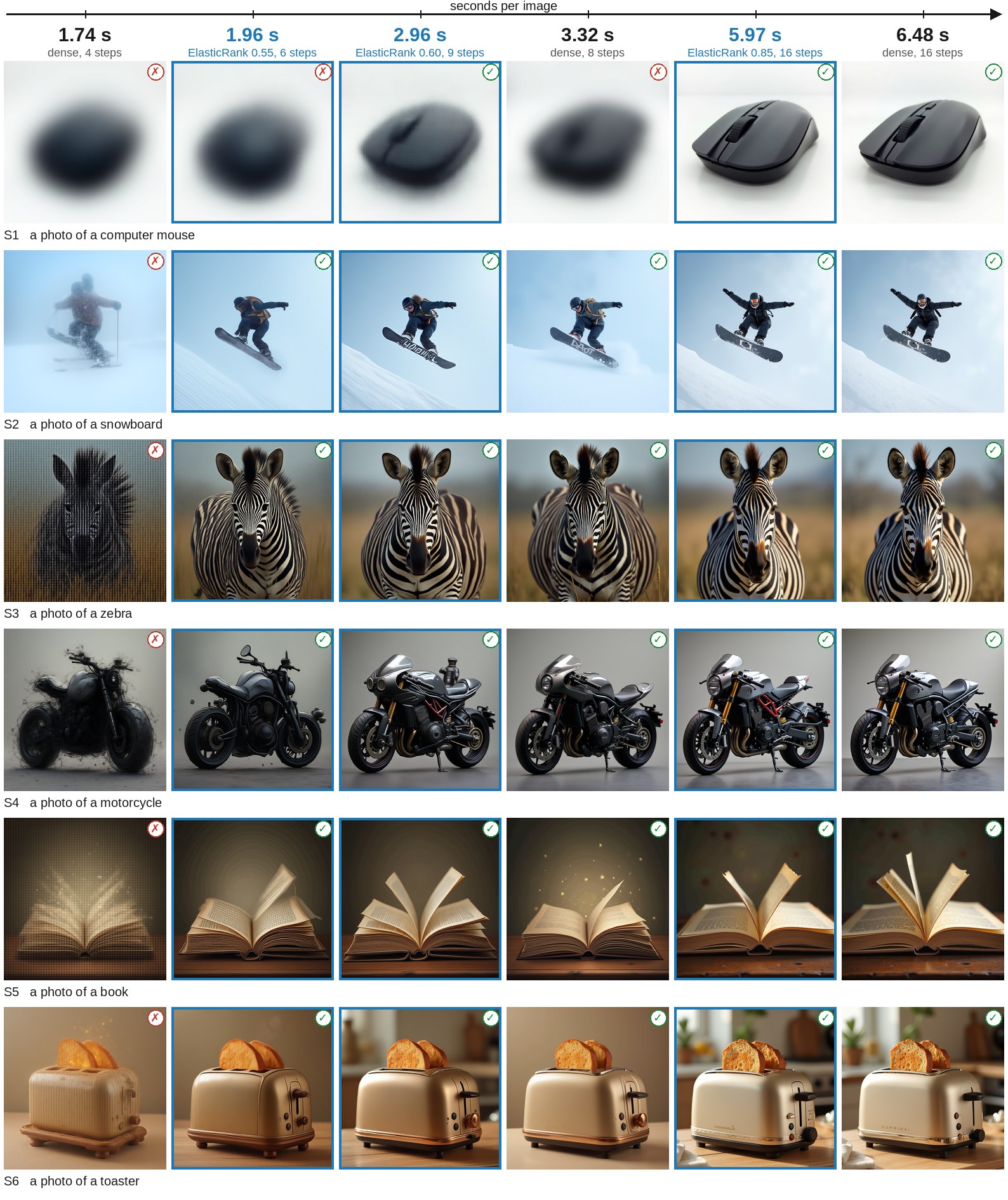}
\caption{Operating-set sample sheet, single object. Columns in order of seconds per
image, dense 4 steps, ElasticRank $\beta$ 0.55 at 6 steps, ElasticRank $\beta$ 0.60 at
9 steps, dense 8 steps, ElasticRank $\beta$ 0.85 at 16 steps, dense 16 steps, the
same seed across a row. Framed columns are the three served picks of
Figure~\ref{fig:overview}. The corner mark is the detector verdict for
that image. Six prompts per task, chosen by the rule in the text.}
\label{fig:samplesheet_single_object}
\end{figure*}

\begin{figure*}[!tp]
\centering
\includegraphics[width=\textwidth]{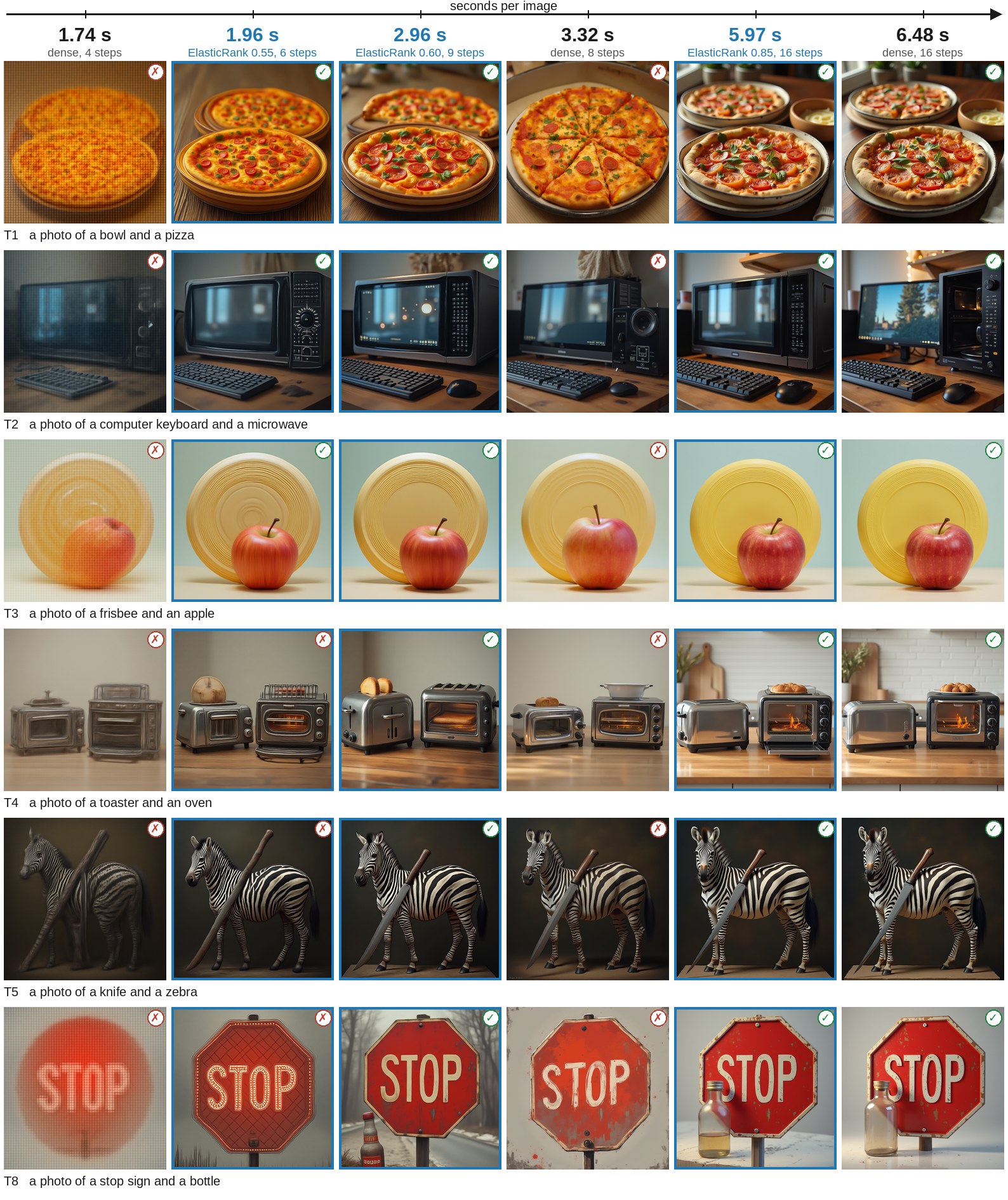}
\caption{Operating-set sample sheet, two object. Columns in order of seconds per
image, dense 4 steps, ElasticRank $\beta$ 0.55 at 6 steps, ElasticRank $\beta$ 0.60 at
9 steps, dense 8 steps, ElasticRank $\beta$ 0.85 at 16 steps, dense 16 steps, the
same seed across a row. Framed columns are the three served picks of
Figure~\ref{fig:overview}. The corner mark is the detector verdict for
that image. Six prompts per task, chosen by the rule in the text.}
\label{fig:samplesheet_two_object}
\end{figure*}

\begin{figure*}[!tp]
\centering
\includegraphics[width=\textwidth]{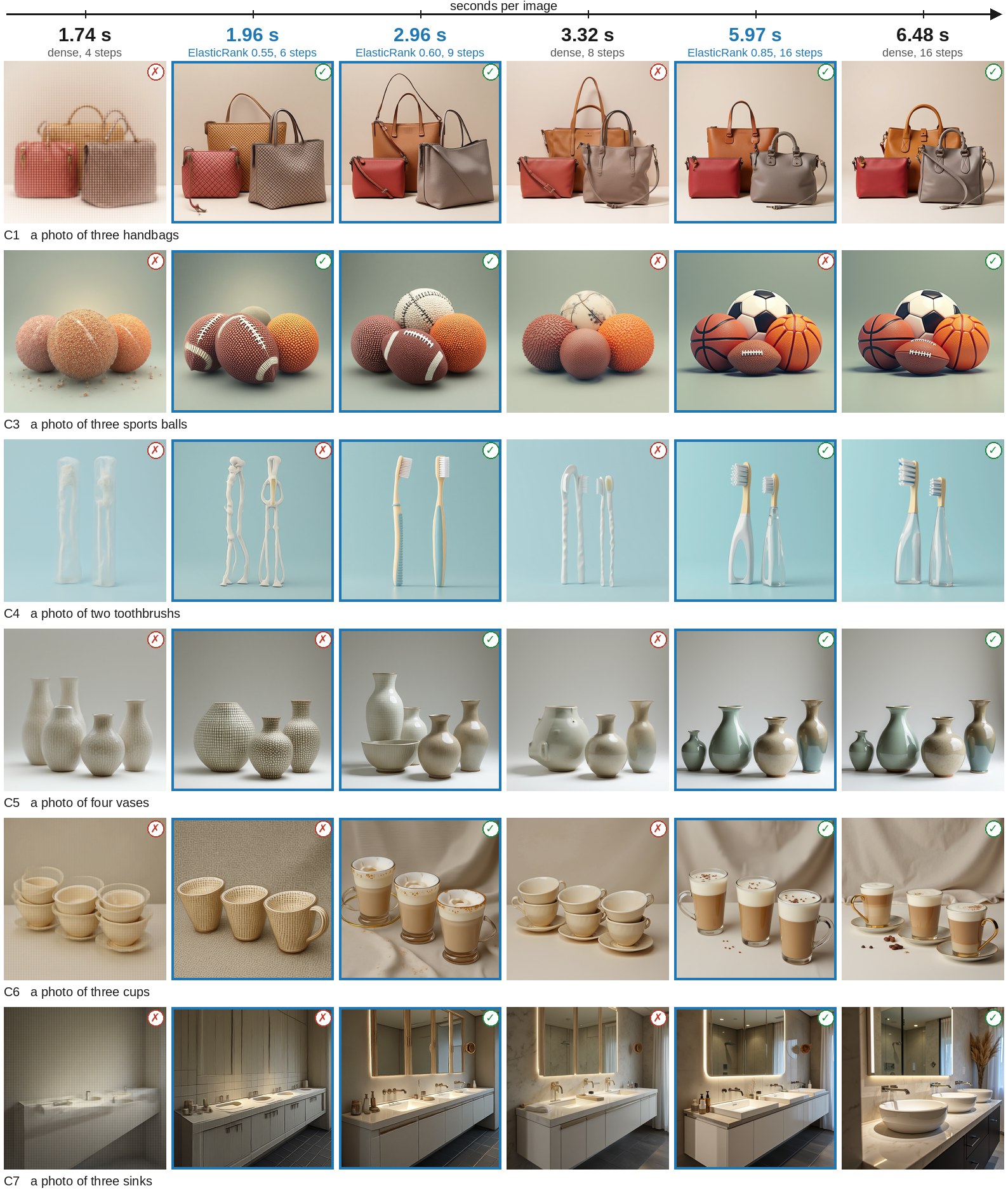}
\caption{Operating-set sample sheet, counting. Columns in order of seconds per
image, dense 4 steps, ElasticRank $\beta$ 0.55 at 6 steps, ElasticRank $\beta$ 0.60 at
9 steps, dense 8 steps, ElasticRank $\beta$ 0.85 at 16 steps, dense 16 steps, the
same seed across a row. Framed columns are the three served picks of
Figure~\ref{fig:overview}. The corner mark is the detector verdict for
that image. Six prompts per task, chosen by the rule in the text.}
\label{fig:samplesheet_counting}
\end{figure*}

\begin{figure*}[!tp]
\centering
\includegraphics[width=\textwidth]{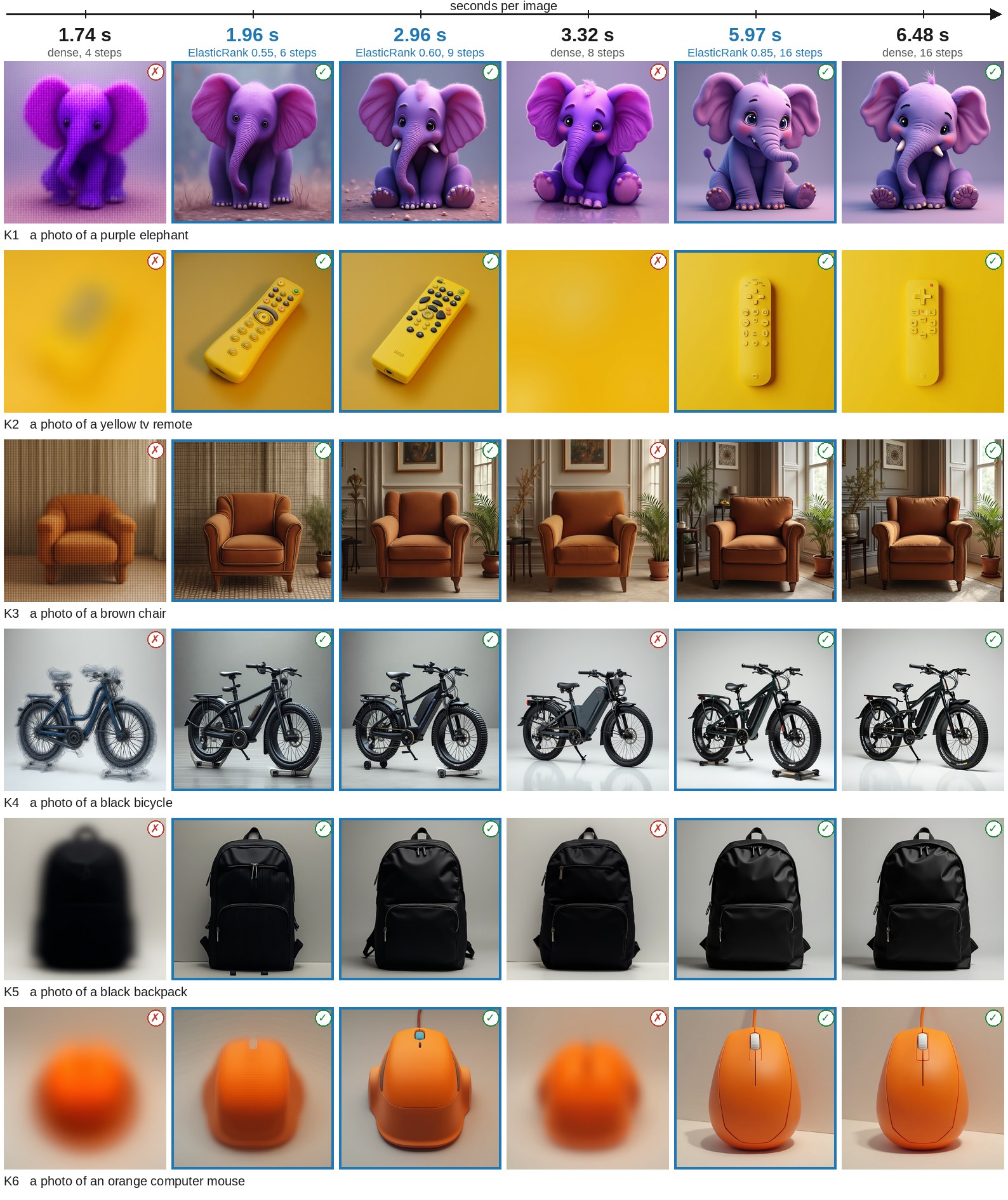}
\caption{Operating-set sample sheet, colors. Columns in order of seconds per
image, dense 4 steps, ElasticRank $\beta$ 0.55 at 6 steps, ElasticRank $\beta$ 0.60 at
9 steps, dense 8 steps, ElasticRank $\beta$ 0.85 at 16 steps, dense 16 steps, the
same seed across a row. Framed columns are the three served picks of
Figure~\ref{fig:overview}. The corner mark is the detector verdict for
that image. Six prompts per task, chosen by the rule in the text.}
\label{fig:samplesheet_colors}
\end{figure*}

\begin{figure*}[!tp]
\centering
\includegraphics[width=\textwidth]{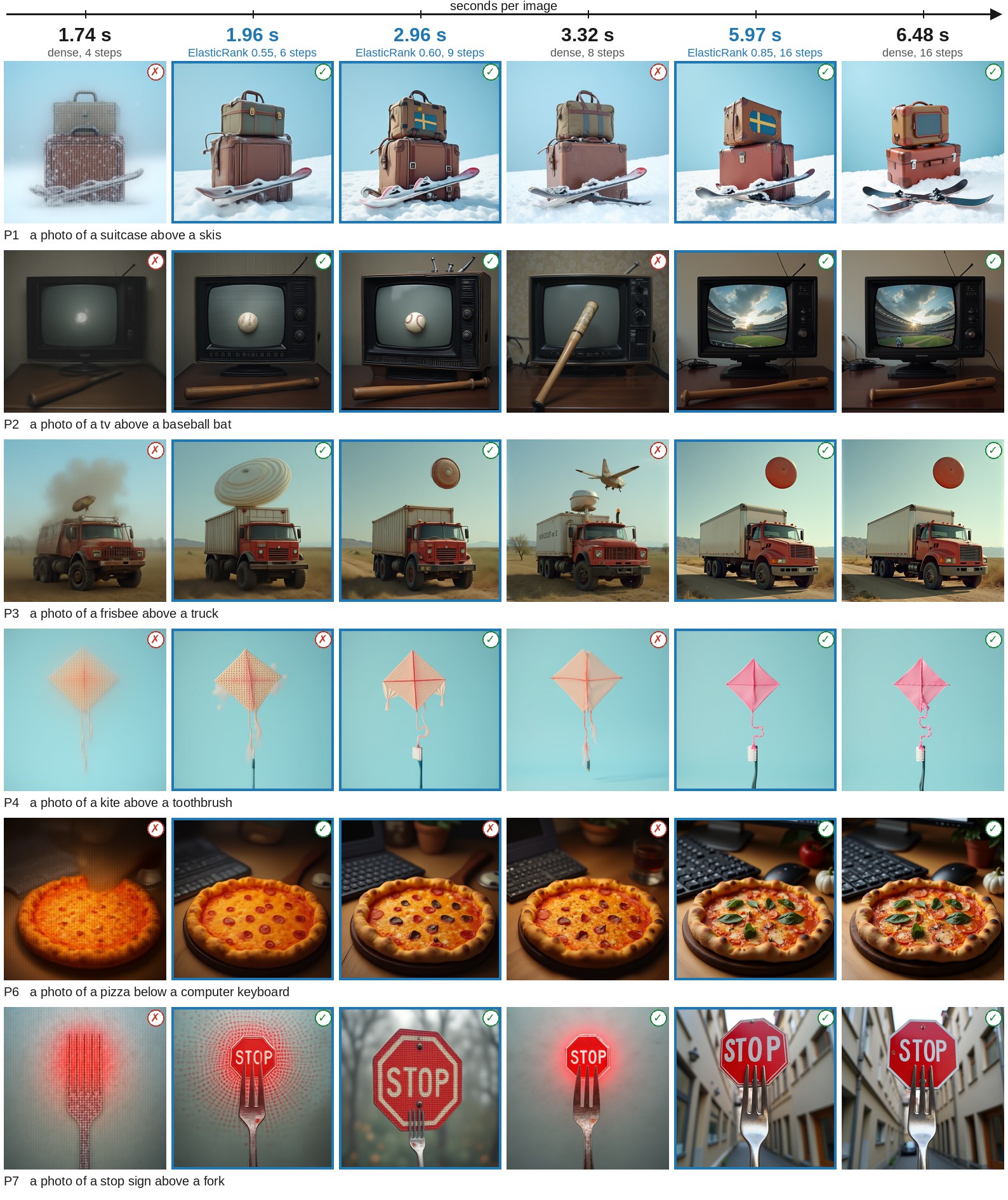}
\caption{Operating-set sample sheet, position. Columns in order of seconds per
image, dense 4 steps, ElasticRank $\beta$ 0.55 at 6 steps, ElasticRank $\beta$ 0.60 at
9 steps, dense 8 steps, ElasticRank $\beta$ 0.85 at 16 steps, dense 16 steps, the
same seed across a row. Framed columns are the three served picks of
Figure~\ref{fig:overview}. The corner mark is the detector verdict for
that image. Six prompts per task, chosen by the rule in the text.}
\label{fig:samplesheet_position}
\end{figure*}

\begin{figure*}[!tp]
\centering
\includegraphics[width=\textwidth]{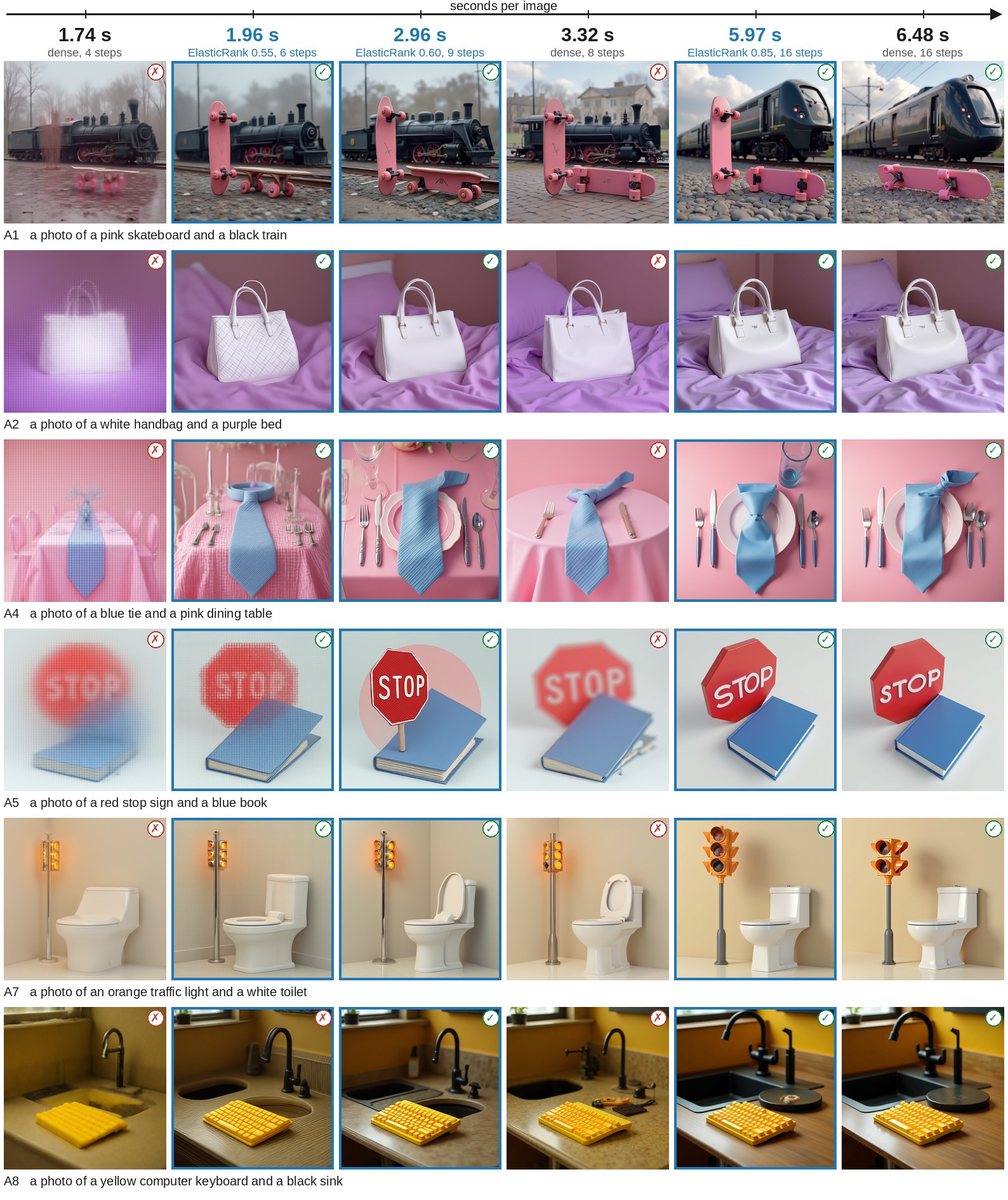}
\caption{Operating-set sample sheet, color attribution. Columns in order of seconds per
image, dense 4 steps, ElasticRank $\beta$ 0.55 at 6 steps, ElasticRank $\beta$ 0.60 at
9 steps, dense 8 steps, ElasticRank $\beta$ 0.85 at 16 steps, dense 16 steps, the
same seed across a row. Framed columns are the three served picks of
Figure~\ref{fig:overview}. The corner mark is the detector verdict for
that image. Six prompts per task, chosen by the rule in the text.}
\label{fig:samplesheet_color_attr}
\end{figure*}

\begin{figure*}[!tp]
\centering
\includegraphics[width=\textwidth]{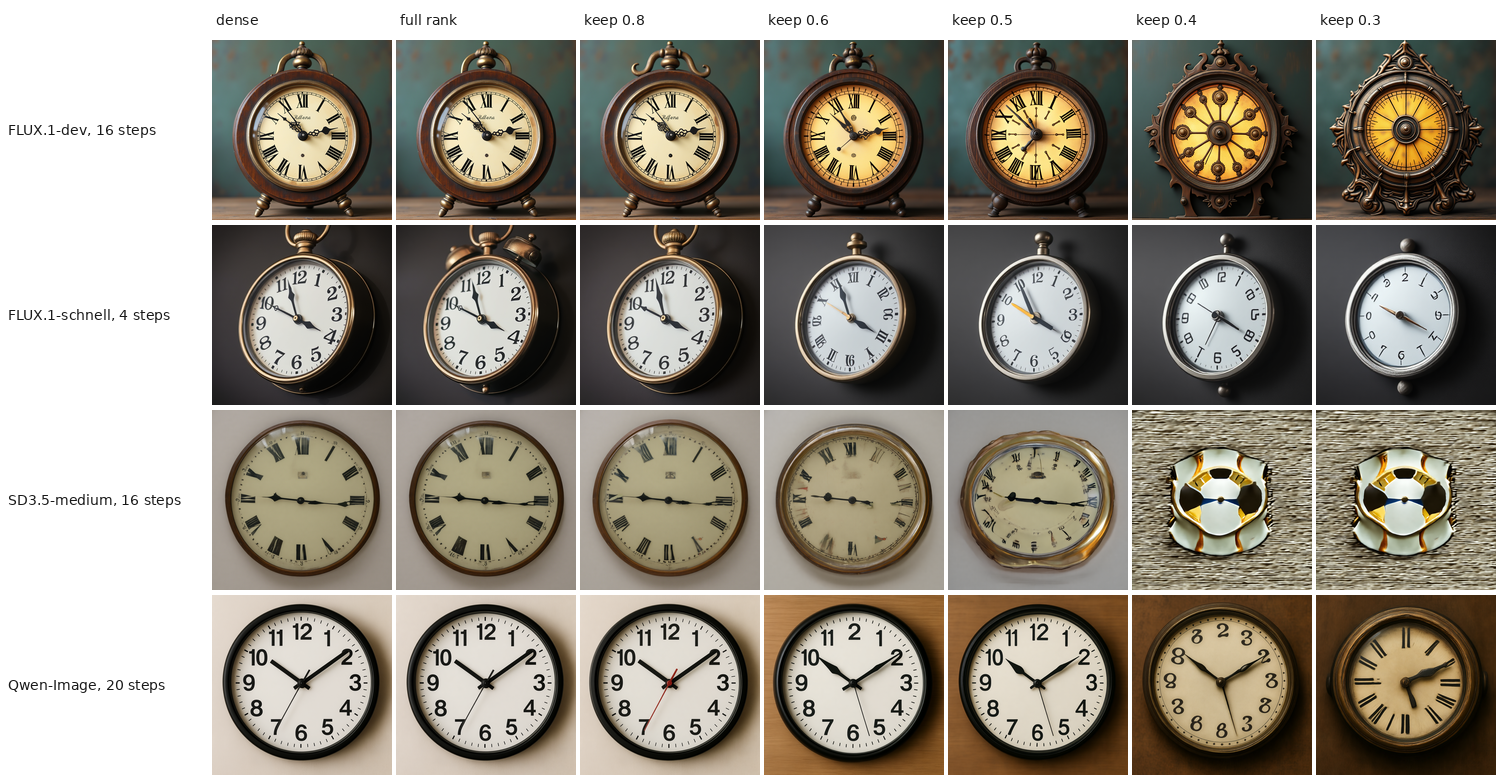}
\caption{Uniform-rank sweep on a common prompt across models,
using each model's serving step count. Each row shows the
dense and full-rank factored references, followed by
uniform keep fractions from 0.8 to 0.3, which are shared
across all models. The seed is fixed within each row.}
\label{fig:samplesmodels}
\end{figure*}
\end{document}